\pdfoutput=1
\documentclass[10pt,twocolumn,letterpaper]{article}

\usepackage[pagenumbers]{cvpr}

\usepackage[T1]{fontenc}
\usepackage{multirow,tabularx,array}
\usepackage{colortbl}
\usepackage{placeins}
\usepackage{microtype}
\usepackage{tikz}
\usepackage{newtxtext}

\usetikzlibrary{arrows.meta}

\usepackage{bm}
\newcommand{\model}{\textsc{CORO-V}}
\newcommand{\dataprefix}{\textsc{CORO}}
\newcommand{\trainingdata}{\dataprefix{}\textsc{-58K}}
\newcommand{\benchmark}{\dataprefix{}\textsc{-Bench}}
\newcommand{\vggtomega}{VGGT-$\Omega$}
\definecolor{linkblue}{rgb}{0.21,0.49,0.74}
\newcommand{\parhead}[1]{\noindent\textbf{#1}\ }
\newcommand{\SO}{\mathrm{SO}(3)}

\newcommand{\video}{\mathcal{V}}
\newcommand{\vwindow}{\bm w}
\newcommand{\vframe}{\bm f}

\newcommand\blfootnote[1]{%
  \begingroup
  \renewcommand\thefootnote{}\footnote{#1}%
  \addtocounter{footnote}{-1}%
  \endgroup
}

\usepackage[
    pagebackref,
    breaklinks,
    colorlinks,
    allcolors=linkblue
]{hyperref}
\usepackage{cuted}

\title{\model{}: Consistent Orientations of Multiple Objects in Video}
\author{Taha Koleilat$^{2,*}$\quad Alborz Rezazadeh Sereshkeh$^{1}$\quad Srinivas Parthasarathy$^{1}$\quad Sowndarya Sundar$^{1}$ \\
Bryan A. Plummer$^{1}$\quad Kah Kuen Fu$^{1}$\quad Jim Thomas$^{1}$\quad Ahmed Abdelreheem$^{1}$ \\
$^{1}$Amazon \quad $^{2}$Concordia University \\[-2pt]
{\small\url{https://coro-v.github.io}} \\[-14pt]
}

\begin{document}
\maketitle

\blfootnote{$^*$Work done during an internship at Amazon.}
\vspace{-3.0em}

\begin{strip}
\centering
\captionsetup{hypcap=false}
\includegraphics[width=0.98\linewidth]{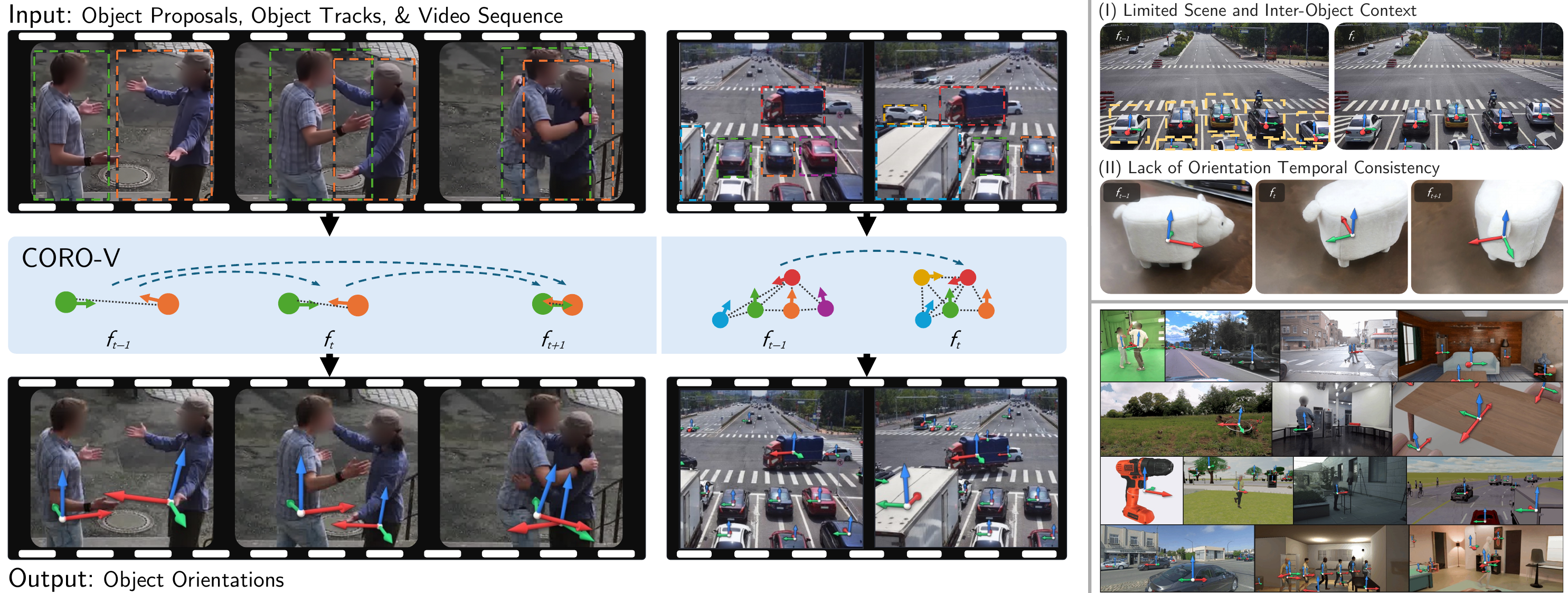}
\captionof{figure}{\textbf{Object orientation in videos.}
\emph{(Left):} Given a video with object boxes and tracks, \model{} estimates
the orientation of every object in every frame across diverse categories and
scenes, decoding each object jointly in the context of other objects
(dotted edges) and linking observations over time (dashed arrows). \emph{(Top right):} single-crop models miss scene and inter-object context (I) and can change orientation abruptly between frames (II). \emph{(Bottom right):} examples from our large-scale, diverse object orientation video dataset.
}
\label{fig:teaser}
\captionsetup{hypcap=true}

\end{strip}

\begin{abstract}
The orientations of objects in a video are not independent: the surrounding scene and the other objects provide cues about an object's orientation, and the way it changes over time provides another.
Current orientation foundation models use neither cue: they estimate each object from a crop and relate at most two of its views.
We introduce \model{} (\textbf{C}onsistent \textbf{OR}ientations of \textbf{O}bjects in \textbf{V}ideo), a model for multi-object orientation estimation in video that exploits both cues.
Given object boxes and tracks, \model{} decodes all objects of a frame from one shared encoding and learns to infer each object from the rest of the scene.
It also predicts how each object rotates between frames, supervised by aligning its 3D points.
It then selects, along each track, the orientations that agree with these rotations.
To train \model{}, we build \trainingdata{}, which brings existing datasets and new synthetic multi-object videos under one semantic convention, with 33.3M annotations over 58.3K videos and 862 classes.
To evaluate it, we introduce \benchmark{}, comprising 2,154 real videos from nine datasets, with consistency metrics that score orientation and its change over time jointly.
On \benchmark{}, \model{} achieves state-of-the-art results, reducing the consistent median error by 11.6$^\circ$ and increasing consistent accuracy by 17.1 points over the best baselines trained on the same data. It runs an order of magnitude faster than prior orientation models on frames with many objects.
\model{} is also useful for downstream tasks: given as text, its orientations improve the spatial reasoning of three frozen vision--language models by 11.5 points on average over Orient Anything V2 cues.
\end{abstract}

\section{Introduction}
\label{sec:intro}

Estimating the orientation of objects is fundamental to how visual
systems reason about and interact with the physical
world~\cite{xiang2014pascal3d,su2015render,tulsiani2015viewpoints,xiang2016objectnet3d,zhou2018starmap,ma2024imagenet3d,wang2025orientanything,wang2025orientanythingv2}.
Knowing which direction an object faces informs AR/VR content
placement~\cite{abdelreheem2025Placeit3d}, embodied navigation and
interaction~\cite{li2022metadrive,wu2025metaurban}, robotic
manipulation~\cite{xiang2018posecnn,wen2024foundationpose,liu2026sinref6d},
egocentric perception~\cite{zhang2022egobody}, and spatial scene
understanding~\cite{brazil2023omni3d,ma20253dsrbench,jung2025egoorientbench,tasnim2026dori,abdelreheem2024scanents3d,achlioptas2020referit_3d}.
Most of these systems observe the world as a video, in which objects
change orientation as they or the camera move. Video also provides more
evidence than a single image: each object is seen under several views,
and alongside other objects in the same
scene~\cite{oramas2017context,lin2022centerposetrack,wen2021bundletrack,periyasamy2024motpose}.
In this paper, we study \emph{multi-object orientation estimation in video}: given an
RGB video with object boxes and tracks, estimate the orientation of every
object in every frame (Fig.~\ref{fig:teaser}).

We introduce \model{}, which builds on the observation that scene context
and temporal relative rotation are informative in complementary ways. A single view can be
ambiguous about the orientation of an object, but the scene and other
objects often contain visual cues about it. Relative rotation does not
determine the orientation itself, but it describes how the orientation
changes between frames. \model{} combines both. A multi-object
orientation decoder estimates the orientation of all objects from a
shared VGGT-$\Omega$ encoding~\cite{wang2025vggt,wang2026vggtomega} of
each frame, and holistic orientation reasoning trains it to infer an
object from the others. In contrast, Orient
Anything~\cite{wang2025orientanything} estimates the orientation of an
object from a crop around it, a design that isolates the object, and Orient Anything V2
(OriAny.V2)~\cite{wang2025orientanythingv2} adds the relative rotation
between only two views. Applied to a video, however, both models process
each object independently, discarding the surrounding scene and the other
objects.

Along each track, a temporal relative-rotation head, supervised by aligning the 3D
points of an object between frames, predicts how each object rotates
between every pair of frames in a window. Finally, anchored orientation
synchronization selects orientations that agree with these rotations.
An obvious alternative is to smooth the per-frame predictions over time.
This does not help as a Kalman filter cannot correct an orientation that is wrong over many frames (Fig.~\ref{fig:teaser}).
Scene context and temporal consistency have been used for narrow
categories or known instances (Sec.~\ref{sec:related_work}), but not for
general objects in videos. \model{} needs no CAD model, reference image,
or depth at inference.

Learning and evaluating this task requires orientation labels that are
consistent across categories, scenes, and time, which existing datasets
do not directly provide. Our training corpus, \trainingdata{}, brings existing
datasets under a common semantic convention and adds synthetic multi-object
videos with moving humans, animals, and vehicles. The synthetic videos are
labeled from the simulated object poses, without per-frame annotation. In
total, the corpus has 58.3K videos, 33.3M object annotations and 862
classes. For evaluation, \benchmark{} gathers 2,154 real videos from nine
datasets, and we propose consistency metrics that score orientation and its
change over time jointly. On \benchmark{}, \model{} nearly halves the
consistent median error of the best baseline, while running an order of
magnitude faster than OriAny.V2 on frames with many objects. Overall, our contributions are:
\begin{itemize}
    \item We propose \model{}, which estimates the orientation of all
    objects in a video jointly, combining scene context within each frame
    with relative rotation along each track.
    \item We introduce \trainingdata{}, which adds new synthetic multi-object videos to existing datasets and unifies their orientation labels, and \benchmark{}, a real-video benchmark with consistency metrics.
    \item We show that \model{} is useful for downstream tasks: given as
    text, its orientations improve the spatial reasoning of frozen
    vision--language models on image and video benchmarks, more than
    cues from OriAny.V2. \model{} also achieves state-of-the-art
    accuracy on single images, averaged over nine benchmarks.
\end{itemize}

\begin{table*}[t]
\centering
\caption{\textbf{Comparison of orientation datasets.} \emph{Orientation} labels the object's front, right, and up axes. \emph{6D pose} is defined in each object's CAD model frame. Diverse: rigid objects, humans, and animals.}
\label{tab:dataset_comparison}
\setlength{\tabcolsep}{3.8pt}
\renewcommand{\arraystretch}{1.15}
\resizebox{\linewidth}{!}{%
\begin{tabular}{@{}l cc ccc cccccc@{}}
\toprule
& \multicolumn{2}{c}{Content}
& \multicolumn{3}{c}{Properties}
& \multicolumn{6}{c}{Scale} \\
\cmidrule(lr){2-3}\cmidrule(lr){4-6}\cmidrule(l){7-12}
Dataset
& Domains & Scenes
& Annotation & \begin{tabular}{@{}c@{}}Real /\\synthetic\end{tabular} & \begin{tabular}{@{}c@{}}Object /\\camera motion\end{tabular}
& \begin{tabular}{@{}c@{}}Fine\\classes\end{tabular} & \begin{tabular}{@{}c@{}}Coarse\\classes\end{tabular} & Videos & Frames & \begin{tabular}{@{}c@{}}Avg. objects\\\# / frame\end{tabular} & \begin{tabular}{@{}c@{}}Object\\BBoxes \#\end{tabular} \\
\midrule
ImageNet3D~\cite{ma2024imagenet3d}
& General objects & In-the-wild
& 3D pose & Real & --
& 189 & -- & 0 & 30.2K & 1.06 & 32.1K \\
Omni3D~\cite{brazil2023omni3d}
& Indoor/outdoor & In-the-wild
& 3D bbox & Real + synthetic & --
& 98 & 21 & 0 & 234.2K & 12.81 & 3.0M \\
WildDet3D~\cite{huang2026wilddet3d}
& In-the-wild & Diverse
& 3D bbox & Real & --
& 625 & 36 & 0 & 1.0M & 3.70 & 3.7M \\
\midrule
Orient Anything V2~\cite{wang2025orientanythingv2}
& 3D assets & Isolated renders
& Orientation & Synthetic & --
& 428 & 36 & 0 & 1.5M & 1.00 & 1.5M \\
\midrule
BOP~\cite{bop_benchmark}
& Household \& industrial & Tabletop \& bins
& 6D pose & Real & Camera
& 201 & 12 & 234 & 291.5K & 3.10 & 0.90M \\
HOT3D~\cite{banerjee2025hot3d}
& Handheld objects & Egocentric
& 6D pose & Real & Object + camera
& 33 & 7 & 4,117 & 617.6K & 4.60 & 2.84M \\
\midrule
\textbf{\trainingdata{} (Ours)}
& \textbf{Diverse} & \textbf{Indoor/outdoor}
& \textbf{Orientation} & \textbf{Real + synthetic} & \textbf{Object + camera}
& \textbf{862} & \textbf{36} & \textbf{58.3K} & \textbf{5.83M} & \textbf{7.35} & \textbf{33.3M} \\
\textbf{\benchmark{} (Ours)}
& \textbf{Diverse} & \textbf{Indoor/outdoor}
& \textbf{Orientation} & \textbf{Real} & \textbf{Object + camera}
& \textbf{19} & \textbf{9} & \textbf{2,154} & \textbf{557.1K} & \textbf{3.84} & \textbf{702.6K} \\
\bottomrule
\end{tabular}%
}
\end{table*}

\section{Related Work}
\label{sec:related_work}

\parhead{Object orientation estimation.}
Orient Anything V1 and V2 are the closest precedents to our task.
V1 estimates front-aligned orientation from a single image, and V2 adds
rotational symmetry and relative rotation from paired
observations~\cite{wang2025orientanything,wang2025orientanythingv2}.
Both are target-centric: they neither share information among objects in a
frame nor use tracks to revise orientation over time.
Earlier viewpoint methods estimate category-specific or transferable
orientation from rendered views, keypoints, or learned representations~\cite{su2015render,tulsiani2015viewpoints,zhou2018starmap,
xiao2021posecontrast}, and MEBOW addresses human body orientation
~\cite{wu2020mebow}.
6DoF methods estimate pose in category-, model-, or reference-defined frames
~\cite{wang2019nocs,goodwin2022zeroshotpose,corsetti2024oryon,
cai2024ov9d,liu2022gen6d,sun2022onepose,labbe2023megapose,
nguyen2024gigapose,lin2024sam6d,wen2024foundationpose,lee2025any6d},
not in semantic front, right, and up axes shared across diverse objects.
\model{} keeps the Orient Anything convention and extends it to multiple
objects in RGB video, without CAD models, reference images, or depth at
inference.

\parhead{Multi-object context and temporal pose.}
Relational viewpoint methods refine azimuth from neighboring-object
configurations in static scenes~\cite{oramas2013allocentric,oramas2017context},
and multi-object pose networks share image features across
objects~\cite{jantos2023poet,liu2024sempose,lee2026yopo,li2026optpose}.
Human-orientation methods estimate body directions for multiple people in an
image~\cite{liu2025jointbdoe}, and Ricci et al.\ jointly estimate head and
body orientation with social formations in surveillance video
~\cite{ricci2015uncovering}.
SemanticOBB predicts front directions of indoor objects from static point
clouds rather than RGB video~\cite{kavian2025semanticobb}.
Relative-rotation methods connect sparse observations of one object
~\cite{zhang2022relpose,lin2024relposepp,wang2025orientanythingv2}, and
video pose methods track category-level pose from depth, point clouds, or RGB
~\cite{wang20196pack,weng2021captra,lin2022centerposetrack}.
MOTPose estimates multi-object 6DoF pose from RGB video with temporal
attention, but for fixed object sets for bin-picking task
~\cite{periyasamy2024motpose}.
Point2Pose tracks unknown objects without CAD models but requires RGB-D
video and reconstructed object maps~\cite{lin2026point2pose}; other systems
likewise estimate pose in instance- or reference-defined
frames~\cite{wen2021bundletrack,wen2023bundlesdf,
wen2024foundationpose,lin2025omnipose6d,deng2019poserbpf,lopo2026hat}.
In contrast, \model{} takes RGB frames, bounding boxes, and object tracks and
estimates front, right, and up for each observation: scene and inter-object
context inform absolute orientation, and relative rotations along tracks
constrain it over time. Tracking and translation are outside our scope.

\parhead{Object orientation datasets and video benchmarks.}
Omni3D unifies six datasets for monocular 3D detection, and WildDet3D-Data
scales promptable detection to over one million images and 13.5K
categories~\cite{brazil2023omni3d,huang2026wilddet3d}.
Both annotate oriented cuboids rather than object-front directions, and
WildDet3D folds yaw into $[0,\pi)$, making front
and back equivalent.
ImageNet3D aligns pose across 200 rigid categories in images,
and the Orient Anything datasets provide front-direction and rotational
symmetry annotations from rendered assets
~\cite{ma2024imagenet3d,wang2025orientanything,
wang2025orientanythingv2}.
Other works provide object-centric videos and pose-annotated
images~\cite{ahmadyan2021objectron,fu2022wild6d,guo2023handal,
jampani2023navi,wang2022phocal} and universal 6DoF benchmarks
~\cite{zhang2024omni6dpose}.
Every9D-21M and related works learn shared object frames from object-centric
videos, but target single-object pose rather than multi-object video scenes
~\cite{sommer2024unsupervisedpose,sommer2026every9d,
fischer2026canonicalframe}.
To the best of our knowledge, \trainingdata{} is the first effort to unify
heterogeneous image and video pose annotations under a common front--right--up convention while retaining scene images and object tracks,
and \benchmark{} evaluates orientation jointly with temporal relative rotation along those tracks.

\begin{figure*}[!t]
    \centering
    \includegraphics[width=1.0\linewidth]{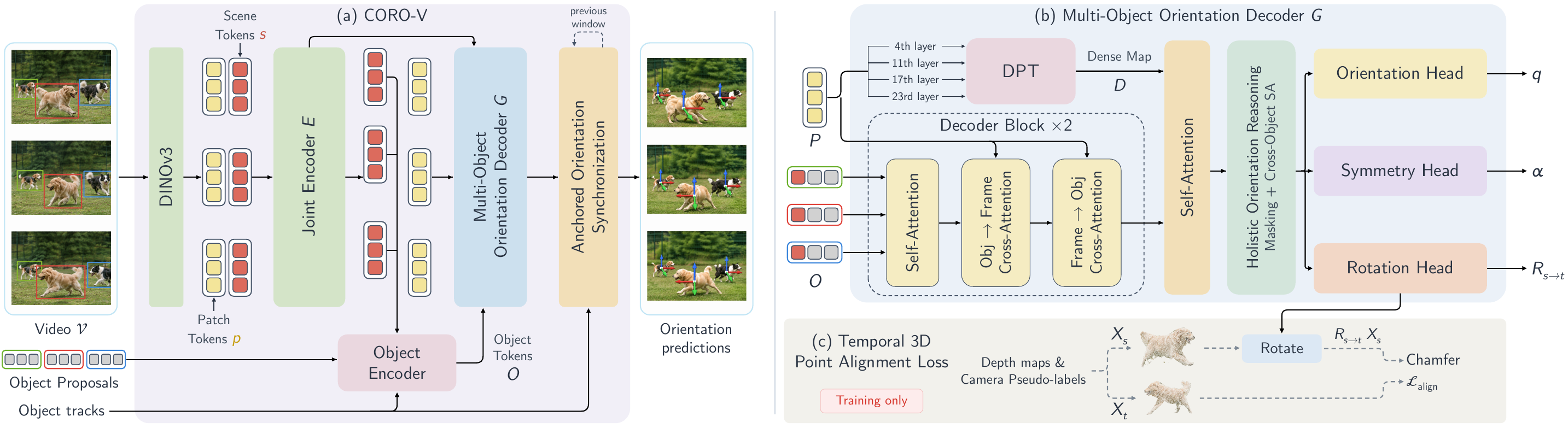}
    \caption{\textbf{Overview of \model{}.}
(a)~\model{} decodes the orientations of all objects in a window from a
shared encoding of its frames. Synchronization then selects, for each
track, orientations that agree with the relative rotations, anchored to
the previous window.
(b)~Each proposal reads its frame and the other objects. During
training, one object is masked. The heads predict $\bm q$, $\alpha$ and
$R_{s\to t}$.
(c)~A training-only loss aligns the back-projected points of each object.}
    \label{fig:framework}
\end{figure*}

\section{\trainingdata{} and \benchmark{}}
\label{sec:data}

\noindent A video provides complementary orientation cues: the
surrounding scene helps determine \emph{which way} an object faces,
while observations over time reveal \emph{how} its orientation changes.
Absolute orientation specifies the object's semantic front, right, and
up directions relative to the camera, whereas relative rotation
describes changes between observations. Learning both requires full
multi-object frames, object tracks and one semantic convention, which
existing data provides only in part. Object-centric renders cover many
categories but show one object at a time~\cite{wang2025orientanythingv2},
and pose datasets follow different coordinate conventions, assigning
different rotation labels to the same physical
orientation~\cite{ahmadyan2021objectron,sommer2026every9d,bop_benchmark}.
\trainingdata{} provides all three, with 58.3K videos, 5.83M frames and
33.3M object annotations in 862 fine classes. It is the only training set in
Table~\ref{tab:dataset_comparison} that combines diverse categories
with object and camera motion.

\noindent\parhead{New synthetic multi-object videos.}
Labeled real videos show few moving categories, mostly people and
vehicles. Our synthetic videos add moving humans to Infinigen
Indoors~\cite{raistrick2023infinigen,raistrick2024infinigenindoors}
scenes, using DIMOS motion~\cite{zhao2023dimos}, and to
Habitat~\cite{savva2019habitat} scenes. Outdoors, we simulate moving
vehicles and pedestrians in MetaDrive~\cite{li2022metadrive} and
MetaUrban~\cite{wu2025metaurban}. We also render moving animals. The
synthetic videos are labeled from the simulated object poses.

\noindent\parhead{Real videos with scene and track context.}
We add real videos covering humans, animals, and objects in indoor and
outdoor scenes and, for category coverage, the OAData
renders~\cite{wang2025orientanythingv2} and the ImageNet3D training
split~\cite{ma2024imagenet3d}. Video observations keep their full
frame, bounding box, and track identity, so surrounding objects serve as
spatial evidence and the rest of the track as temporal evidence.

\noindent\parhead{Unifying orientation conventions.}
Retaining a scene is not enough if one dataset's forward axis
corresponds to another's right or back. We unify source poses into
semantic \emph{front}, \emph{right}, and \emph{up} axes using geometry,
metadata, and anatomical landmarks. Uncertain assignments are reviewed
across views, and verified labels are propagated where poses or tracks
permit. We also annotate rotational symmetry, since some objects admit
multiple equivalent horizontal orientations. For articulated subjects,
the body frame determines the global orientation. This shared convention makes
heterogeneous sources usable for the same prediction task.

\noindent\parhead{Temporal supervision from object tracks.}
Object tracks also supervise how orientation changes over time. We
sample observation pairs within and across temporal windows to learn
object rotations and enforce consistent estimates along each track.
These rotations capture both object and camera motion and do not
require known semantic front directions.

\noindent\parhead{\benchmark{} for object orientation in video.}
Existing orientation benchmarks use single images or object crops, so
they cannot test temporal consistency. \benchmark{} gathers 2,154 real
videos with 557.1K frames and 702.6K object annotations from nine
datasets of humans, animals, driving scenes, and everyday objects. It
covers object and camera motion, varying occlusion, and multiple
objects per scene, enabling evaluation of orientation accuracy and
temporal consistency. Details are in
the supplementary material.

\section{\model{}: Method Description}
\label{sec:method}

As input, we assume a video $\video=\{\vframe_i\}_{i=1}^{N}$ of $N$ RGB frames, together with 2D bounding boxes and track identities that link the observations of each object across frames.
For object $l$ in frame $\vframe_i$, given its box $\bm b_{i,l}$, the goal is to estimate its orientation $\bm R_{i,l}\in SO(3)$ relative to the camera, i.e., its front, right, and up directions.

Orient Anything V2~\cite{wang2025orientanythingv2} builds on the feed-forward 3D reconstruction model VGGT~\cite{wang2025vggt} but is designed, like Orient Anything V1~\cite{wang2025orientanything}, for a crop of one object, and accepts at most two views.
\model{} instead processes the video in consecutive, non-overlapping windows of $K$ frames, ordered by their timestamps, and estimates the orientations of all objects in a window $\vwindow$ jointly.

\model{} relies on two complementary sources of information: scene context and temporal relative rotation (\Cref{fig:framework}).
Within each frame, a multi-object orientation decoder uses scene context to estimate the orientations of all objects jointly (\cref{sec:orientation_decoder}).
Along each track, a temporal relative-rotation head predicts how the object rotates between frames, supervised by angle labels and a 3D point alignment loss (\cref{sec:orientation_rel}).
Neither estimate suffices on its own: a single view can remain ambiguous, and relative rotations do not determine orientation.
Anchored orientation synchronization combines the two, selecting, for each track, the per-frame orientations that agree with the predicted rotations (\cref{sec:orientation_sync}).

\subsection{Input Encoding}
\noindent\parhead{Video Encoding.}
To get visual embeddings for the video frames, we follow VGGT-$\Omega$~\cite{wang2026vggtomega}.
First, DINOv3~\cite{simeoni2025dinov3} encodes the $M$ image patches of the $j$-th frame of window $\vwindow$ into visual feature embeddings $p_{\vwindow,j}\in\mathbb{R}^{M\times d}$.
Then, the features $p_{\vwindow,j}$ of each frame are augmented with a learned camera token $c\in\mathbb{R}^{1\times d}$ and learned scene tokens $s\in\mathbb{R}^{16\times d}$, shared across frames, and the frames of the window are passed together to a transformer encoder $E$ that alternates attention within each frame and across the frames:
\begin{equation}
  F_{\vwindow,j} = E\big(\{[\,c;\,s;\,p_{\vwindow,j}\,]\}_{j=1}^{K}\big),
  \label{eq:video_encoding}
\end{equation}
where $F_{\vwindow,j}=[\,C_{\vwindow,j};\,S_{\vwindow,j};\,P_{\vwindow,j}\,]\in\mathbb{R}^{(17+M)\times d}$ are the final features of frame $j$, consisting of its camera token $C_{\vwindow,j}\in\mathbb{R}^{1\times d}$, scene tokens $S_{\vwindow,j}\in\mathbb{R}^{16\times d}$ and patch tokens $P_{\vwindow,j}\in\mathbb{R}^{M\times d}$.
The number of frames $K$ in a window varies during training and is fixed at inference. Details are in the supplementary material.

\noindent\parhead{Object Proposals Encoding.}
First, we encode the top-left and bottom-right corners of each object proposal $l$ as two tokens $o_{\vwindow,j}^{l}\in\mathbb{R}^{2\times d}$, using a coordinate MLP and a learned embedding for each corner, similar to the box prompts of SAM 2~\cite{ravi2025sam2}. A shared MLP encodes the patch positions of $P_{\vwindow,j}$, so boxes and patches share one coordinate frame.
Then, we obtain the proposal feature $O_{\vwindow,j}^{l}\in\mathbb{R}^{18\times d}$ by concatenating the scene tokens of its frame, with learned role embeddings $\Theta\in\mathbb{R}^{16\times d}$ added, and its corner tokens:
\begin{equation}
  O_{\vwindow,j}^{l} = \big[\, S_{\vwindow,j} + \Theta \,;\; o_{\vwindow,j}^{l} \,\big].
\label{eq:proposal_encoding}
\end{equation}
The first two tokens of $O_{\vwindow,j}^{l}$ predict the absolute orientation and the symmetry of the object. The third token predicts its relative rotation between two frames of the window.
We use the track identities to link the proposals of each object across the frames of the window, and mask the proposals of frames in which the object has no box.

\subsection{Multi-Object Orientation Decoder}
\label{sec:orientation_decoder}
The goal is to predict the orientation of each object $l$ in the $j$-th frame of window $\vwindow$.
The appearance of an object alone can be ambiguous about its orientation, for example when the object is partially visible due to occlusion or truncation, or affected by motion blur or poor lighting.
The neighboring objects in the scene can reduce these ambiguities.

\begin{table*}[!ht]
\centering
\caption{\textbf{Multi-object orientation estimation on \benchmark{}.} $\dagger$: front direction only. $*$: trained on \trainingdata{}. Best results are in \textbf{bold}.}
\label{tab:video_results}
\setlength\tabcolsep{2.2pt}
\renewcommand{\arraystretch}{1.05}
\resizebox{\linewidth}{!}{%
\begin{tabular}{l*{20}{c}}
\toprule
\multirow{2}{*}{Method}
 & \multicolumn{2}{c}{Overall}
 & \multicolumn{2}{c}{3DPW}
 & \multicolumn{2}{c}{EgoBody}
 & \multicolumn{2}{c}{PFERD}
 & \multicolumn{2}{c}{3DDogs-Lab}
 & \multicolumn{2}{c}{nuScenes$^\dagger$}
 & \multicolumn{2}{c}{ONCE$^\dagger$}
 & \multicolumn{2}{c}{A2D2}
 & \multicolumn{2}{c}{DAIR-V2X$^\dagger$}
 & \multicolumn{2}{c}{Objectron}
 \\
\cmidrule(lr){2-3}\cmidrule(lr){4-5}\cmidrule(lr){6-7}\cmidrule(lr){8-9}\cmidrule(lr){10-11}\cmidrule(lr){12-13}\cmidrule(lr){14-15}\cmidrule(lr){16-17}\cmidrule(lr){18-19}\cmidrule(lr){20-21}
 & CMed$\downarrow$ & CAcc$\uparrow$ & CMed$\downarrow$ & CAcc$\uparrow$ & CMed$\downarrow$ & CAcc$\uparrow$ & CMed$\downarrow$ & CAcc$\uparrow$ & CMed$\downarrow$ & CAcc$\uparrow$ & CMed$\downarrow$ & CAcc$\uparrow$ & CMed$\downarrow$ & CAcc$\uparrow$ & CMed$\downarrow$ & CAcc$\uparrow$ & CMed$\downarrow$ & CAcc$\uparrow$ & CMed$\downarrow$ & CAcc$\uparrow$ \\
\midrule
OriAny.V1~\cite{wang2025orientanything}
  & 58.9 & 25.7 & 24.3 & 25.5 & 32.9 & 15.8 & 47.4 & 7.2 & 69.8 & 4.8
  & 80.3 & 23.0 & 103.4 & 26.1 & 9.7 & 75.0 & 136.1 & 23.9 & 26.0 & 29.6 \\
OriAny.V2~\cite{wang2025orientanythingv2}
  & 81.2 & 13.0 & 30.4 & 22.2 & 38.3 & 7.9 & 24.6 & 16.1 & 29.4 & 5.0
  & 95.9 & 13.0 & 166.0 & 8.4 & 175.3 & 9.6 & 148.1 & 14.4 & 23.1 & 20.8 \\
OriAny.V2 + KF \cite{wang2025orientanythingv2}
  & 80.1 & 13.5 & 29.3 & 23.5 & 38.2 & 7.7 & 24.3 & 17.8 & 30.0 & 5.4
  & 94.2 & 12.4 & 164.6 & 8.2 & 175.2 & 9.7 & 142.3 & 14.3 & 22.7 & 22.6 \\
Qwen3-VL-8B~\cite{bai2025qwen3vl}
  & 87.3 & 15.3 & 85.8 & 8.0 & 73.9 & 4.2 & 110.0 & 1.4 & 62.2 & 4.9
  & 123.7 & 8.7 & 86.1 & 21.5 & 151.7 & 27.8 & 68.8 & 26.6 & 23.2 & 34.8 \\
\midrule
\textbf{\textit{Trained on \trainingdata{}}} \\
OriAny.V1$^*$ \cite{wang2025orientanything}
  & 23.4 & 36.9 & 13.2 & 56.9 & 21.2 & 25.4 & 23.3 & 18.1 & 21.2 & 27.5
  & 15.5 & 48.4 & 36.8 & 37.8 & 26.0 & 42.5 & 33.5 & 38.2 & 19.7 & 37.2 \\
OriAny.V2$^*$ \cite{wang2025orientanythingv2}
  & 24.6 & 34.7 & 12.5 & 62.7 & 19.9 & 27.4 & 23.7 & 17.6 & 17.6 & 35.3
  & 13.4 & 53.1 & 21.7 & 42.5 & 59.0 & 19.7 & 22.0 & 40.5 & 31.3 & 13.8 \\
OriAny.V2$^*$ + KF \cite{wang2025orientanythingv2}
  & 24.6 & 36.0 & 11.7 & 66.1 & 19.7 & 28.1 & 23.4 & 18.4 & 17.1 & 39.1
  & 12.7 & 54.9 & 22.1 & 42.8 & 57.6 & 20.0 & 25.9 & 40.0 & 31.0 & 14.7 \\
Cube R-CNN$^*$~\cite{brazil2023omni3d}
  & 58.0 & 23.1 & 34.5 & 13.8 & 26.3 & 16.2 & 94.3 & 0.9 & 133.9 & 9.2
  & 43.1 & 30.7 & 79.1 & 26.3 & 9.4 & 75.3 & 44.0 & 31.9 & 57.1 & 4.0 \\
WildDet3D$^*$~\cite{huang2026wilddet3d}
  & 37.1 & 25.7 & 20.1 & 30.0 & 24.0 & 23.9 & 40.6 & 6.7 & 20.7 & 22.5
  & 49.2 & 23.9 & 58.9 & 27.7 & 10.1 & 65.8 & 76.1 & 19.9 & 34.6 & 10.8 \\
Qwen3-VL-8B$^*$~\cite{bai2025qwen3vl}
  & 28.9 & 41.1 & 13.5 & 51.4 & 26.3 & 19.1 & 47.8 & 13.1 & 17.7 & 40.3
  & 20.3 & 44.2 & 19.1 & 47.0 & \textbf{3.7} & 90.2 & 88.6 & 30.2 & 22.7 & 34.2 \\
\midrule
\textbf{\model{}} (VGGT)
  & 13.8 & 52.9 & 11.0 & 66.1 & 18.4 & 32.6 & 21.8 & 27.5 & \textbf{15.6} & \textbf{46.6}
  & 7.8 & 64.3 & 11.9 & 54.0 & 4.1 & \textbf{92.7} & 12.4 & 52.5 & 20.7 & 39.8 \\
\textbf{\model{}} (VGGT-$\Omega$)
  & \textbf{11.8} & \textbf{58.2} & \textbf{9.7} & \textbf{75.3} & \textbf{16.8} & \textbf{35.1} & \textbf{18.4} & \textbf{35.3} & 16.4 & 41.0
  & \textbf{5.5} & \textbf{75.2} & \textbf{9.6} & \textbf{58.3} & 9.2 & 89.5 & \textbf{8.2} & \textbf{57.5} & \textbf{12.5} & \textbf{56.4} \\
\bottomrule
\end{tabular}}
\end{table*}

To this end, we employ two decoder blocks.
Each block first applies self-attention within the $18$ tokens of each proposal $O_{\vwindow,j}^{l}$, which conditions the scene tokens of the proposal on its own box and yields updated features $\tilde{O}_{\vwindow,j}^{l}$.
It then applies two-way cross-attention between $\tilde{O}_{\vwindow,j}^{l}$ and the patch tokens $P_{\vwindow,j}$ of its frame (object-to-frame and frame-to-object).
So, a proposal can attend to the patches of its box while still attending to the rest of the frame.
The two blocks adapt the two-way mask decoder of SAM~\cite{kirillov2023segment} from segmentation to orientation, where each proposal starts from the scene tokens of its frame, and its output tokens predict orientation instead of a mask.

The patch tokens capture the context of the whole frame on a coarse grid, whereas the orientation of small or distant objects also depends on fine local detail. To address this, we complement them with a dense map $D_{\vwindow,j}$ at four times the resolution of the patch grid. A DPT-style block~\cite{ranftl2021dpt} produces this map by upsampling and fusing the patch tokens of four layers of the joint encoder, including early layers that retain more local detail. The block is initialized from the VGGT-$\Omega$ depth head and fine-tuned during training. After the decoder blocks, each proposal attends to $D_{\vwindow,j}$, combining the context of the frame with fine spatial detail. We denote the resulting decoder as $\mathcal{G}$ and the output tokens of object $l$ as
\begin{equation}
\ddot{O}^{l}_{\vwindow,j} = \mathcal{G}\big(\tilde{O}^{l}_{\vwindow,j},\, P_{\vwindow,j},\, D_{\vwindow,j}\big) \in \mathbb{R}^{18 \times d}.
\label{eq:decoder_output}
\end{equation}

\noindent\parhead{Holistic Orientation Reasoning.}
Co-existing objects in a scene are typically arranged in relation to each other. For example, people in a meeting room face each other and share the orientation of the chairs they sit on.
To use such relations, \model{} applies self-attention (SA) across the $L$ objects of frame $j$ after the decoder.
Attention alone, however, does not ensure that the model relies on the other objects, so we also train it to recover masked objects from their context. During training, we mask the decoded tokens $\ddot{O}^{m}_{\vwindow,j}$ of one random object $m$ in one frame of each window $\vwindow$, and keep only its corner tokens $o^{m}_{\vwindow,j}$ and the role embeddings $\Theta$ of Eq.~\eqref{eq:proposal_encoding}.
Each object $l \neq m$ attends to all objects, while the masked object attends only to the others:
\begin{equation}
  \hat{O}^{m}_{\vwindow,j} = \mathrm{SA}\big(\,[\,\Theta;\, o^{m}_{\vwindow,j}\,],\; \{\ddot{O}^{k}_{\vwindow,j}\}_{k \neq m}\big).
  \label{eq:holistic}
\end{equation}
The outputs of $m$ can therefore only be inferred from the other objects, and are supervised with the same losses as those of all other objects. At inference, no object is masked.
To our knowledge, such masked-object training has not been used for orientation estimation from images or video.

\noindent\parhead{Prediction Heads.}
We employ three prediction heads: (a) an orientation head that predicts the orientation of an object, (b) a symmetry head that predicts its rotational symmetry order, and (c) a temporal relative-rotation head that predicts the rotation of the object between two ordered frames of the same window. Each head reads its own token among the $18$ tokens $\hat{O}^{l}_{\vwindow,j}\in\mathbb{R}^{18\times d}$ of the object in each frame.
Following Orient Anything~\cite{wang2025orientanything}, the orientation head predicts a distribution $\bm q^{l}_{\vwindow,j}$ over $1^\circ$ bins for each of azimuth, elevation, and roll.
The symmetry head predicts the rotational symmetry order $\alpha^{l}$ of the object about its up axis.
Orient Anything V2~\cite{wang2025orientanythingv2} encodes symmetry as multiple peaks of the azimuth distribution, but an ambiguous view, e.g., an unclear front, also produces several peaks. Predicting symmetry separately lets \cref{sec:orientation_sync} distinguish the two cases and resolve an ambiguous view using the other frames of the object in the window and the previous window.
For two frames $s<t$ of a window, the temporal relative-rotation head is an MLP on the relative-rotation tokens of both frames. It predicts the rotation $\hat{R}^{l}_{s\to t}$ of the object from frame $s$ to frame $t$, as the sine and cosine of its three angles, together with a confidence $\hat{c}^{l}_{s,t}\in[0,1]$. Since all tokens come from one encoding of the window, this costs one MLP per pair, whereas Orient Anything V2 encodes each pair of views separately.

\subsection{Temporal 3D Point Alignment Loss}
\label{sec:orientation_rel}
The temporal relative-rotation head is trained with a loss on the sine and cosine of its three angles. This loss treats each angle separately and never compares the rotation of an object as a whole with what is observed in the two frames.
We also require the two observations of the object to align in 3D under the predicted rotation. Point-based pose losses~\cite{xiang2018posecnn} need a CAD model, which most objects in video lack, so we obtain both point sets by back-projecting the pixels inside the box of object $l$ with the depth predicted by the pretrained, frozen \vggtomega{}, and center and scale them to obtain $X^{l}_{s}$ and $X^{l}_{t}$. We then minimize a robust Chamfer distance
\begin{equation}
  \mathcal{L}_{\mathrm{align}} = \mathrm{CD}\big(\hat{R}^{l}_{s\to t}\, X^{l}_{s},\; X^{l}_{t}\big).
  \label{eq:point_alignment}
\end{equation}
We apply $\mathcal{L}_{\mathrm{align}}$ to objects with a finite symmetry order. Details are in the supplementary material.

\subsection{Anchored Orientation Synchronization}
\label{sec:orientation_sync}
Our goal is to obtain, for each object $l$, orientations that are consistent over the video.
The heads provide two estimates that need not agree: an orientation per frame, given by the modes of $\bm q^{l}_{\vwindow,j}$, and a rotation $\hat{R}^{l}_{s\to t}$ between frames. When the front of the object is unclear, $\bm q^{l}_{\vwindow,j}$ can peak both at the correct azimuth and $180^\circ$ away from it, and the most likely mode may change from frame to frame. In addition, windows are processed independently.

We select the orientations of each object over all its frames jointly. For object $l$ in frame $j$, we keep a few candidate orientations $Q^{l,(h)}_{\vwindow,j}$ from the modes of $\bm q^{l}_{\vwindow,j}$, including the $90^\circ$, $180^\circ$ and $270^\circ$ turns of the most likely azimuth, and choose one candidate $h_j$ per frame by minimizing
\begin{equation}
  E^{l} = \sum_{j} u_j(h_j) + \lambda \sum_{s<t} \phi_{st}(h_s, h_t),
  \label{eq:sync_energy}
\end{equation}
where $u_j$ is the negative log-probability of a candidate and $\phi_{st}$ is the squared angle between the rotation implied by two candidates and $\hat{R}^{l}_{s\to t}$, weighted by the confidence $\hat{c}^{l}_{s,t}$ and minimized over the rotations allowed by the symmetry order $\alpha^{l}$.
Before computing $u_j$, a light graph network over the frames of the track re-scores $\bm q^{l}_{\vwindow,j}$. It is trained to maximize the probability of the correct candidates, \ie those within $30^\circ$ of the ground truth, under the energy of \cref{eq:sync_energy}.
We minimize \cref{eq:sync_energy} approximately with one round of min-sum message passing~\cite{felzenszwalb2006efficient}, as in discrete rotation synchronization~\cite{crandall2011discrete}, and output the orientation of the selected candidates.

To connect consecutive windows, the belief of the object in the last frame of the previous window is added as a cost to its first frame in the current window. Since this anchor is soft, a window whose frames agree on a different orientation can override an earlier error. Past windows are never revised, so inference is causal and requires a single pass over the video.

\subsection{Training Objective}
\label{sec:training}
We train all components jointly with
\begin{equation}
  \mathcal{L} = \mathcal{L}_{\mathrm{ori}} + \mathcal{L}_{\mathrm{sym}} + \mathcal{L}_{\mathrm{rel}} + \lambda_{\mathrm{align}}\,\mathcal{L}_{\mathrm{align}} + \mathcal{L}_{\mathrm{sync}} + \mathcal{L}_{\mathrm{cam}},
  \label{eq:total_loss}
\end{equation}
with $\lambda_{\mathrm{align}}=0.1$.
$\mathcal{L}_{\mathrm{ori}}$ and $\mathcal{L}_{\mathrm{sym}}$ are cross-entropies on $\bm q^{l}_{\vwindow,j}$, over all symmetry-equivalent orientations, and on $\alpha^{l}$.
$\mathcal{L}_{\mathrm{rel}}$ regresses $\hat{R}^{l}_{s\to t}$ and trains $\hat{c}^{l}_{s,t}$ to predict its error.
$\mathcal{L}_{\mathrm{align}}$ and $\mathcal{L}_{\mathrm{sync}}$ are defined in \cref{sec:orientation_rel,sec:orientation_sync}, and $\mathcal{L}_{\mathrm{cam}}$ supervises the relative camera rotation of the \vggtomega{} camera head to retain the geometry of the encoder.
Each training sample, from video windows, view pairs, or camera-annotated sequences, is supervised only with the labels it has. Details are in the supplementary material.

\section{Experiments}
\label{sec:experiments}

\begin{figure*}[!t]
\centering
\includegraphics[width=0.98\textwidth]{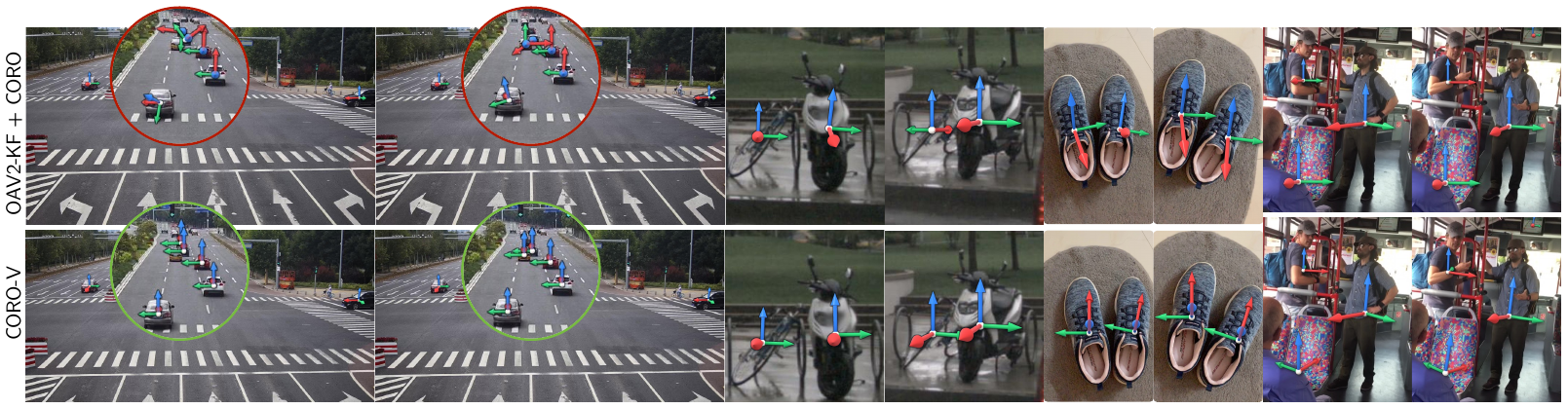}
\caption{\textbf{Qualitative comparison on \benchmark{}.}
Each example shows two consecutive frames. \emph{(Top):} OriAny.V2$^{*}$ + KF (Orient Anything V2 trained on
\trainingdata{} with Kalman filtering). \emph{(Bottom):} \model{}. Arrows show
the predicted front, right, and up directions. OriAny.V2$^{*}$ + KF
reverses the front of objects in crowded scenes and between frames,
while \model{} stays consistent with the scene and over time.}
\label{fig:qualitative}
\end{figure*}

\subsection{Experimental Setup}
\label{sec:setup}

We train \model{} on \trainingdata{} (Sec.~\ref{sec:data}) and evaluate it on multi-object orientation estimation in videos using \benchmark{}. To verify that training on videos does not come at the expense of single-image performance, we follow the evaluation protocol in ~\cite{wang2025orientanythingv2,wang2025orientanything} and also report zero-shot orientation estimation on nine single-image benchmarks. Additional results on relative rotation estimation and rotational symmetry recognition are in the supplementary materials.

\subsubsection{Metrics}
\label{sec:metrics}

Existing orientation benchmarks score each frame on its own. In a video,
predictions must also agree with one another: two orientations, each within
$\tau$ of the ground truth, can imply a rotation between them that is off by
up to $2\tau$. As part of \benchmark{}, we therefore score orientation and
its change over time jointly. For an object observed at frames $s$ and $t$, let $R_s, R_t$ be the
ground-truth orientations and $\hat{R}_s, \hat{R}_t$ the predictions. The
orientation error is $\epsilon_t = d_{\SO}(R_t, \hat{R}_t)$, and the
relative-rotation error is
\begin{equation}
  \delta_{st} = d_{\SO}\big(R_t R_s^\top,\; \hat{R}_t \hat{R}_s^\top\big).
  \label{eq:rre_metric}
\end{equation}
We call a pair of consecutive observations \emph{consistent at $\tau$} if
$\epsilon_s \le \tau$, $\epsilon_t \le \tau$ and $\delta_{st} \le \tau/2$.
The last condition is deliberately stricter than the $2\tau$ that accurate
frames alone would allow, so that a pair passes only if the change between
frames is itself accurate. \emph{Consistent accuracy} (CAcc@$\tau$) is the
fraction of consistent pairs, and the \emph{consistent median error} (CMed)
is the median of the smallest $\tau$ at which a pair is consistent,
$\max(\epsilon_s, \epsilon_t, 2\delta_{st})$. We report CAcc@15$^\circ$.
Prior evaluations score absolute orientation and relative rotation
separately~\cite{wang2025orientanythingv2,zhang2022relpose,wang2023posediffusion};
our metrics require both to hold for the same pair. Each metric is computed
per track. CAcc is then averaged over tracks; CMed is the median over tracks.

For single images, relative rotation and symmetry, we follow Orient
Anything V2~\cite{wang2025orientanythingv2} and report the median geodesic
error (Med) and the accuracy at $30^\circ$ (Acc@30).

\subsubsection{Baselines}
We compare with the orientation models OriAny.V1 and
OriAny.V2~\cite{wang2025orientanything,wang2025orientanythingv2}, the image-based 3D
detectors Cube R-CNN~\cite{brazil2023omni3d} and
WildDet3D~\cite{huang2026wilddet3d}, and the vision-language
model Qwen3-VL-8B~\cite{bai2025qwen3vl}. For videos, we also apply a per-track
Kalman filter to OriAny.V2. To separate the effect of our data from that of
our model, each baseline is reported with its released weights as well as trained
on \trainingdata{} (marked with $*$).

\subsection{Multi-Object Orientation Estimation in Videos}
\label{sec:main_video_results}

As shown in Table~\ref{tab:video_results}, \model{} outperforms all
baselines, reaching a CMed of 11.8$^\circ$ and a CAcc@15 of 58.2\%. Training
on \trainingdata{} improves every baseline but does not close the gap since
the best trained baselines reach 23.4$^\circ$ CMed (OriAny.V1$^*$) and 41.1\%
CAcc@15 (Qwen3-VL-8B$^*$). Applying a Kalman filter to each track of
OriAny.V2$^*$ leaves its performance nearly unchanged (24.6$^\circ$ CMed in
both cases, 36.0\% vs.\ 34.7\% CAcc@15): filtering as a post-processing step
can only smooth the per-frame predictions, and it cannot correct them when
they are wrong.

The advantage persists where the appearance of a single object is
ambiguous (Table~\ref{tab:occlusion_multi_objects}). Under heavy occlusion,
\model{} reaches a CAcc@15 of 66.9\%, 18.8 percentage points above the best
baseline. In crowded scenes with 20 or more objects per frame, it reaches
59.6\%, 15.4 points above the best baseline. A plausible reason is that
\model{} infers each object jointly with the others in the frame, so other
objects can inform the orientation of one that is hard to see.

\begin{table}[t]
\centering
\caption{\textbf{Occlusion and crowded scenes on \benchmark{} (CAcc@15).}
Occlusion is the fraction of an object's box covered by closer objects
(Light 5--25\%, Heavy $\geq$50\%). Object bins count annotated objects per
frame. $*$: trained on \trainingdata{}.}
\label{tab:occlusion_multi_objects}
\footnotesize
\setlength{\tabcolsep}{3pt}
\renewcommand{\arraystretch}{1.05}
\begin{tabular}{lcccccc}
\toprule
\multirow{2}{*}{Method}
 & \multicolumn{2}{c}{Occlusion}
 & \multicolumn{4}{c}{\# Objects per frame} \\
\cmidrule(lr){2-3}\cmidrule(lr){4-7}
 & Light & Heavy & 2--4 & 5--9 & 10--19 & $\geq$20 \\
\midrule
OriAny.V1              & 42.8 & 31.1 & 34.1 & 39.7 & 37.4 & 21.7 \\
OriAny.V2              & 11.7 & 9.9  & 11.9 & 10.1 & 10.5 & 12.8 \\
Qwen3-VL-8B       & 21.6 & 16.7 & 19.3 & 19.7 & 16.2 & 19.8 \\
\midrule
\textbf{\textit{Trained on \trainingdata{}}} \\
OriAny.V1$^*$         & 50.5 & 30.2 & 45.1 & 41.5 & 38.1 & 38.7 \\
OriAny.V2$^*$          & 46.1 & 35.6 & 41.3 & 40.8 & 39.9 & 44.2 \\
Cube R-CNN$^*$    & 47.5 & 34.0 & 34.6 & 43.8 & 40.6 & 26.2 \\
WildDet3D$^*$     & 38.4 & 29.9 & 35.6 & 36.8 & 33.9 & 17.9 \\
Qwen3-VL-8B$^*$   & 57.0 & 48.1 & 53.8 & 59.8 & 47.2 & 30.5 \\
\midrule
\textbf{\model{}} (VGGT)          & 71.0 & 61.3 & 62.9 & 69.5 & 64.9 & 50.7 \\
\textbf{\model{}} (VGGT-$\Omega$) & \textbf{76.0} & \textbf{66.9} & \textbf{68.5} & \textbf{72.7} & \textbf{68.1} & \textbf{59.6} \\
\bottomrule
\end{tabular}
\end{table}

\subsection{Zero-shot Object Orientation in Images}
\label{sec:image_results}

On single images, \model{} achieves a median error of 15.1$^\circ$ and an Acc@30 of 69.1\%, outperforming all baselines, including those trained on \trainingdata{}, by 6.8 points (see Table~\ref{image_results}).
\model{} also leads in zero-shot relative rotation (99.3\% and 70.8\% Acc@30 on low and large angles) and symmetry recognition (71.4\%) (see supplementary material).

\subsection{Ablation Studies}
\label{sec:ablations}

\begin{figure}[!t]
    \centering
    \includegraphics[width=\linewidth]{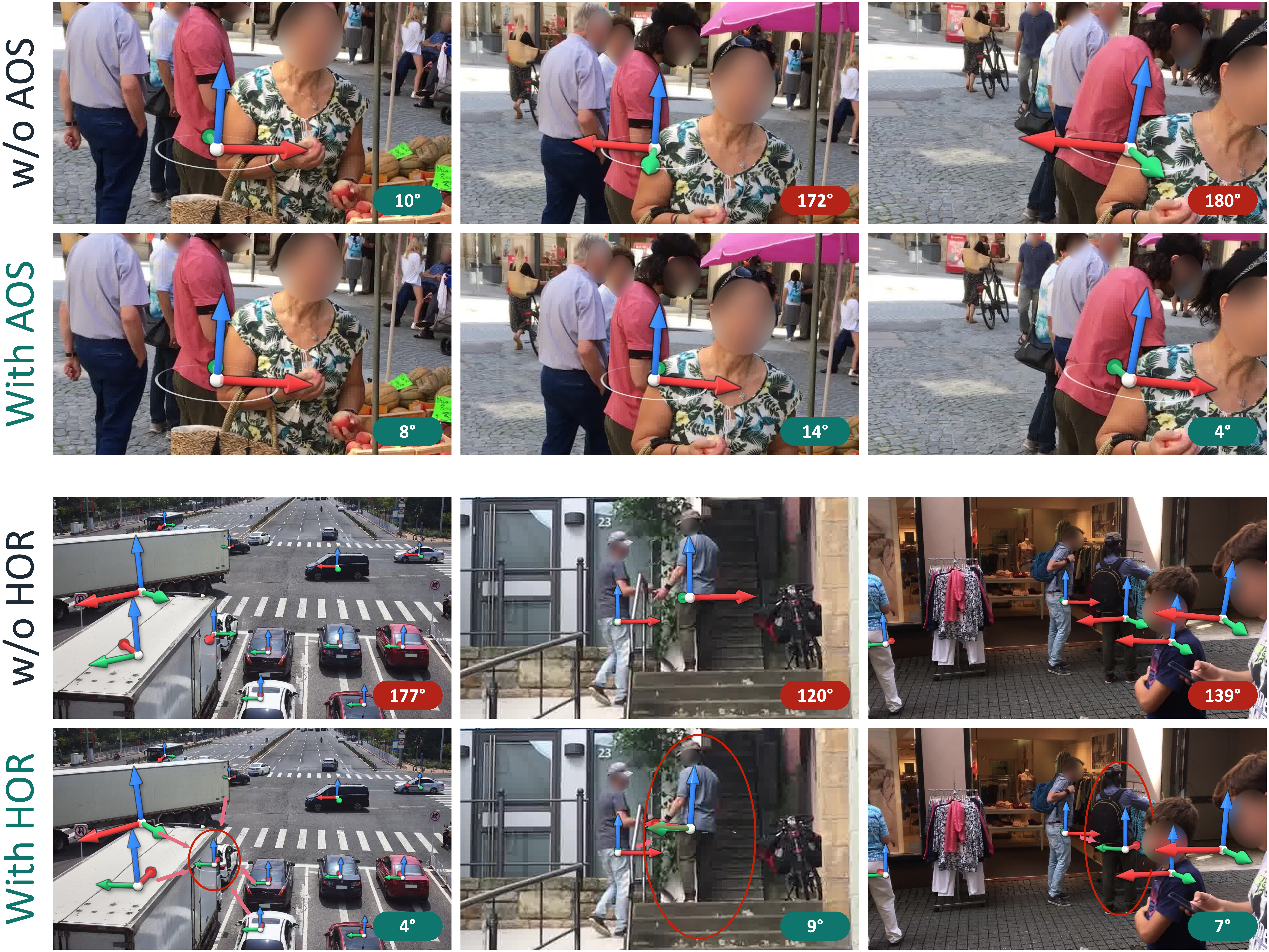}
    \caption{\textbf{Qualitative ablation.} Predictions without \emph{(top)} and
    with \emph{(bottom)} anchored orientation synchronization (AOS) and holistic orientation reasoning (HOR). Numbers show the angular error.}
    \label{fig:qual_ablations}
\end{figure}

\noindent\parhead{Proposed Components.}
We progressively add each component to assess its contribution to spatial and temporal orientation estimation (see Table~\ref{tab:component_ablation}). The
Multi-Object Orientation Decoder gives the largest gain, reducing CMed from
31.8$^\circ$ to 14.4$^\circ$, showing the benefit of decoding multiple objects from shared scene features. Temporal 3D Point Alignment and Holistic Orientation Reasoning further improve CAcc@15 by 1.6 and 2.1 points, respectively, by strengthening rotation estimation and exploiting inter-object context. Finally, Anchored Orientation Synchronization adds 2.4 points, as it enforces consistency across frames. Together, these gains show that scene-level and temporal reasoning provide complementary improvements (see Fig. \ref{fig:qual_ablations}).

\begin{table}[t]
\centering
\begin{minipage}[t]{0.555\linewidth}
\caption{\textbf{Object orientation in single images.}
Averages over nine benchmarks. $*$: trained on \trainingdata{}.}
\label{image_results}
\end{minipage}\hfill
\begin{minipage}[t]{0.425\linewidth}
\caption{\textbf{Orientation cues for VLMs.} Accuracy (\%).}
\label{tab:vlm_orientation_cues}
\end{minipage}
\par\vspace{-6pt}
\resizebox{\linewidth}{!}{%
\begin{tabular}[t]{@{}l@{\hspace{10pt}}l@{}}
\begin{tabular}[t]{lcc}
\toprule
Method & Med$\downarrow$ & Acc@30$\uparrow$ \\
\midrule
OriAny.V1~\cite{wang2025orientanything} & 38.0 & 53.9 \\
OriAny.V2~\cite{wang2025orientanythingv2} & 37.2 & 58.8 \\
Qwen3-VL-8B~\cite{bai2025qwen3vl} & 67.3 & 35.5 \\
\midrule
OriAny.V1$^*$ & 27.2 & 62.3 \\
OriAny.V2$^*$ & 27.1 & 60.6 \\
Cube R-CNN$^*$~\cite{brazil2023omni3d} & 38.2 & 41.5 \\
WildDet3D$^*$~\cite{huang2026wilddet3d} & 30.5 & 51.9 \\
Qwen3-VL-8B$^*$~\cite{bai2025qwen3vl} & 24.4 & 59.7 \\
\midrule
\textbf{\model{}} (VGGT) & 16.8 & 68.0 \\
\textbf{\model{}} (VGGT-$\Omega$) & \textbf{15.1} & \textbf{69.1} \\
\bottomrule
\end{tabular}
&
\begin{tabular}[t]{lcc}
\toprule
Cues & 3DSR$\uparrow$ & DSI$\uparrow$ \\
\midrule
\multicolumn{3}{l}{\textit{Qwen3-VL-8B}} \\
No cues   & 39.3 & 15.1 \\
OriAny.V2 & 60.2 & 15.9 \\
\model{}  & \textbf{72.3} & \textbf{28.5} \\
\midrule
\multicolumn{3}{l}{\textit{Qwen3-VL-32B}} \\
No cues   & 43.9 & 18.3 \\
OriAny.V2 & 62.6 & 19.9 \\
\model{}  & \textbf{74.5} & \textbf{31.7} \\
\midrule
\multicolumn{3}{l}{\textit{InternVL3.5-38B}} \\
No cues   & 29.1 & 14.6 \\
OriAny.V2 & 49.6 & 17.5 \\
\model{}  & \textbf{60.5} & \textbf{26.9} \\
\bottomrule
\end{tabular}
\end{tabular}}
\end{table}

\begin{table}[t]
\centering
\caption{\textbf{Cumulative Component ablation.}}
\label{tab:component_ablation}
\footnotesize
\setlength{\tabcolsep}{2pt}
\renewcommand{\arraystretch}{1.1}
\begin{tabularx}{\linewidth}{>{\raggedright\arraybackslash}Xcccc}
\toprule
\multirow{2}{*}{Variant} & \multicolumn{2}{c}{Video} & \multicolumn{2}{c}{Image} \\
\cmidrule(lr){2-3}\cmidrule(lr){4-5}
 & CMed$\downarrow$ & CAcc$\uparrow$ & Med$\downarrow$ & Acc@30$\uparrow$ \\
\midrule
VGGT-$\Omega$ + orientation head
  & 31.79 & 43.41 & 28.21 & 59.47 \\
+ Multi-Object Orientation Decoder
  & 14.41 & 52.19 & 16.48 & 67.27 \\
+ Temporal 3D Point Alignment
  & 13.74 & 53.75 & 15.66 & 67.80 \\
+ Holistic Orientation Reasoning
  & 12.59 & 55.81 & 15.14 & 69.08 \\
+ Anchored Orientation Sync.
  & \textbf{11.82} & \textbf{58.17} & \textbf{15.14} & \textbf{69.08} \\
\bottomrule
\end{tabularx}
\end{table}

\begin{figure}[t]
    \centering
    \includegraphics[width=0.97\linewidth]{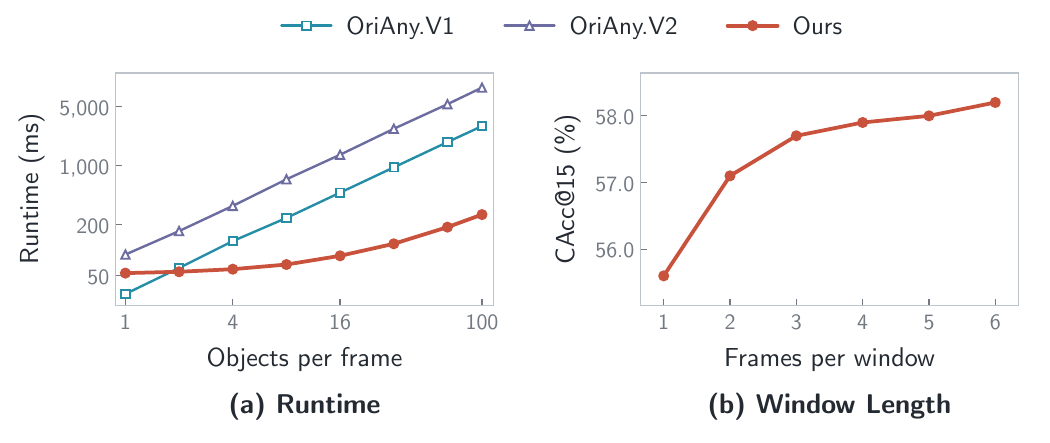}
\caption{\textbf{Runtime and window size.} (a) Runtime versus objects
per frame. (b) CAcc@15 versus window length.}
    \label{fig:runtime_and_window_size}
\end{figure}

\noindent\parhead{Joint Encoder Backbone.}
Tables~\ref{tab:video_results} and~\ref{tab:occlusion_multi_objects} show that even with a VGGT backbone, our model outperforms all baselines, achieving 13.8$^\circ$ CMed and 52.9\% CAcc@15, while VGGT-$\Omega$ further improves these to 11.8$^\circ$ and 58.2\%. This indicates that our advantage stems primarily from the proposed architecture rather than the choice of backbone.

\noindent\parhead{Runtime.}
\label{sec:runtime-main} Figure~\ref{fig:runtime_and_window_size}\hyperref[fig:runtime_and_window_size]{(a)} shows inference runtime as the number of objects per frame increases. By encoding each frame once and sharing its features across objects, runtime remains $11\times$ faster than OriAny.V1 and $33\times$ faster than OriAny.V2 at 100 objects, showing the efficiency of joint multi-object decoding over crop-based processing.

\noindent\parhead{Window Size.}
We vary the temporal window length to assess the benefit of additional frames (see Fig.~\ref{fig:runtime_and_window_size}\hyperref[fig:runtime_and_window_size]{(b)}). Adding a second frame yields the largest gain, while longer windows provide diminishing improvements, peaking at six frames.

\subsection{Qualitative Results}
\label{sec:qualitative}
Figure~\ref{fig:qualitative} shows that \model{} produces more accurate and temporally consistent orientation predictions across video frames, even under occlusion and in crowded multi-object scenes, compared with OriAny.V2.

\subsection{Orientation Cues for Spatial Reasoning}
\label{sec:spatial_reasoning}
\label{sec:vlm}

We provide the predicted orientations, symmetries, and, for videos, object
motion and camera rotation as text to off-the-shelf VLMs, without
fine-tuning (Table~\ref{tab:vlm_orientation_cues}). Compared with
OriAny.V2 cues, \model{} cues improve Qwen3-VL-32B-Thinking by 11.9 points
on the orientation category of 3DSR-Bench~\cite{ma20253dsrbench} and by
11.8 points on DSI-Bench~\cite{zhang2025dsibench}. Qwen3-VL-8B and
InternVL3.5-38B show the same trend.

\section{Conclusion}
\label{sec:conclusion}

We present \model{}, a model for consistent multi-object orientation
estimation in video that combines shared scene context with temporal
rotation synchronization. We also introduce \trainingdata{} and
\benchmark{}, with consistency metrics that jointly score orientation and its change over time. On videos and single images, \model{}
outperforms all baselines, including those trained on the same data. Its orientations are also useful downstream, improving the spatial
reasoning of frozen VLMs.

\section{Limitations and Future Work}
\label{sec:limitations}

\noindent Like prior orientation models, \model{} takes object boxes as
input, and it also takes their tracks in videos using off-the-shelf detectors/trackers. Coupling \model{} with a detector and
tracker is a natural extension.

{
    \small
    \bibliographystyle{ieeenat_fullname}
    \bibliography{main}
}

\clearpage
\appendix
\renewcommand{\thesection}{\Alph{section}}
\setcounter{section}{0}
\renewcommand{\thetable}{S\arabic{table}}
\renewcommand{\thefigure}{S\arabic{figure}}
\setcounter{table}{0}
\setcounter{figure}{0}
\renewcommand{\theHsection}{supp-\arabic{section}}
\maketitlesupplementary
\raggedbottom
\renewcommand{\dbltopfraction}{0.90}
\renewcommand{\textfraction}{0.08}
\renewcommand{\dblfloatpagefraction}{0.80}
\widowpenalty=10000
\clubpenalty=10000
\brokenpenalty=10000

\section{\trainingdata{} Construction}
\label{supp:data}

\trainingdata{} spans 35 sources across five domains totaling 58.3K videos, 5.83M frames, 33.3M object annotations, and 862 fine-grained classes (36 coarse classes).
Table~\ref{tab:dataset} details the per-source inventory: 31 absolute-supervision sources (including OAData multi-view renders and the ImageNet3D training split) and 4 relative-only sources contributing 397 videos, 87,569 frames, and 247,638 camera-rotation pairs.

\parhead{Unified annotation.}
All source poses are mapped to shared semantic front, up, and right axes (Appendix~\ref{supp:annotation}), verified across views, and propagated via object poses or reviewed tracks while retaining full-scene and track context.

\parhead{Label availability.}
Each source supervises only its provided quantities: heading-only data supervise azimuth without constraining elevation or roll, symmetry labels denote equivalent orientations, and geometric alignment applies only where valid 3D structure exists.

\section{Unified Semantic Orientation Annotation}
\label{supp:annotation}
\label{sec:annotation}

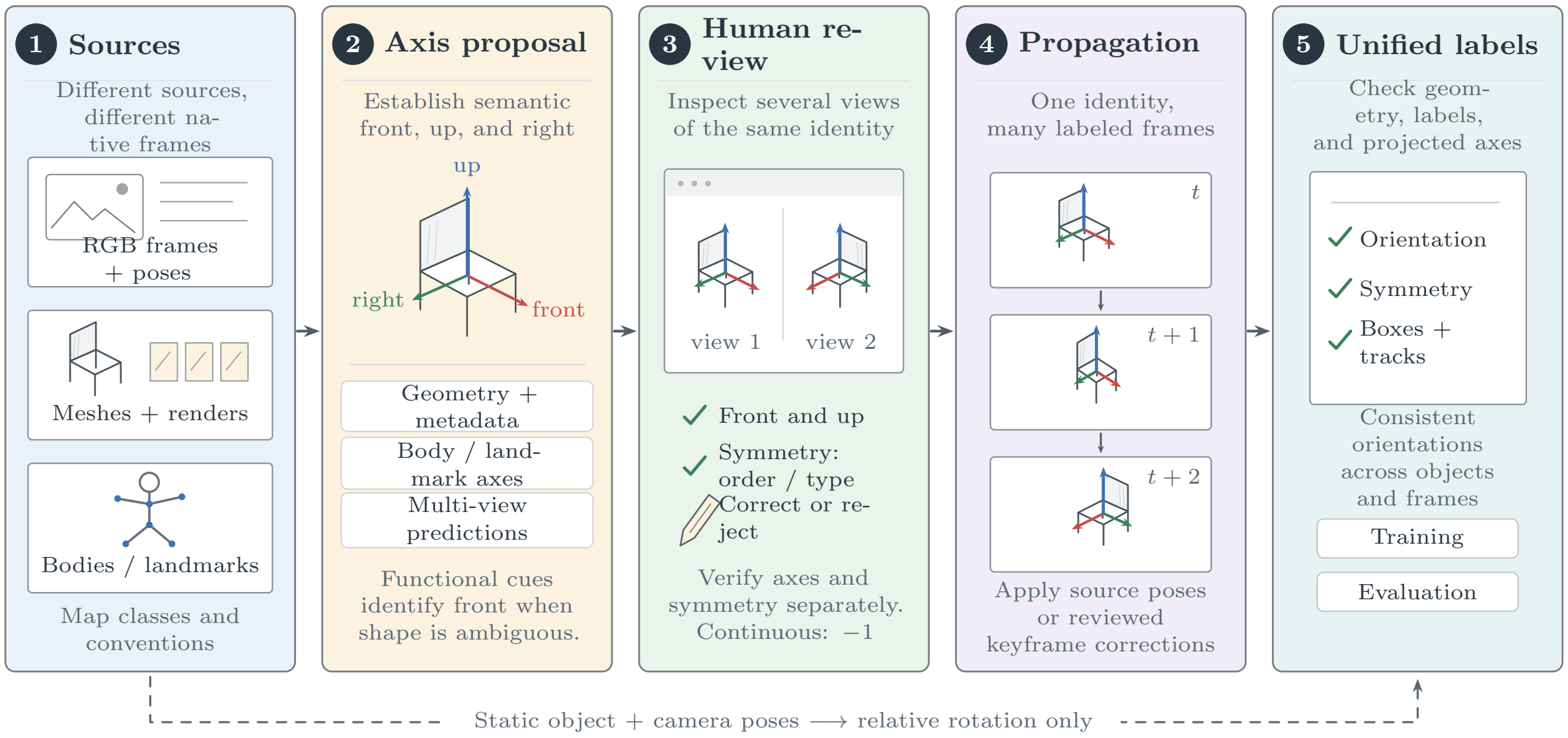
\begin{figure*}[t]
  \centering
  \resizebox{\textwidth}{!}{%
    \begingroup
    \renewcommand{\rmdefault}{cmr}
    \renewcommand{\bfdefault}{bx}
    \fontencoding{OT1}\fontfamily{cmr}\selectfont
    \definecolor{apInk}{HTML}{293641}
    \definecolor{apMuted}{HTML}{596775}
    \definecolor{apBlue}{HTML}{EAF1F8}
    \definecolor{apSand}{HTML}{FBF2DF}
    \definecolor{apMint}{HTML}{EAF3EC}
    \definecolor{apLilac}{HTML}{F0EDF8}
    \definecolor{apTeal}{HTML}{E7F3F2}
    \definecolor{apFront}{HTML}{C64F48}
    \definecolor{apRight}{HTML}{39845C}
    \definecolor{apUp}{HTML}{3D72B4}

    \newcommand{\apPanel}[2]{%
      \path[draw=apInk!65,fill=#2,line width=.55pt,rounded corners=3pt]
        (#1,0) rectangle ++(3.2,-7.35);
    }
    \newcommand{\apChair}[1]{%
      \begin{scope}[scale=#1,line width=.55pt,line cap=round,line join=round]
        \path[draw=apInk!85,fill=white] (-.55,-.02)--(.02,.23)--(.57,-.05)--(0,-.32)--cycle;
        \path[draw=apInk!85,fill=apInk!6] (-.55,-.02)--(.02,.23)--(.02,.84)--(-.55,.57)--cycle;
        \draw[apInk!85] (-.55,-.02)--(-.55,-.47) (0,-.32)--(0,-.78)
          (.57,-.05)--(.57,-.50) (.02,.23)--(.02,-.17);
        \draw[apInk!18,line width=.35pt] (-.47,.06)--(-.44,.52) (-.38,.11)--(-.35,.57);
      \end{scope}%
    }
    \newcommand{\apAxes}[1]{%
      \begin{scope}[scale=#1,line width=.85pt,-{Stealth[length=1.2mm,width=.9mm]}]
        \draw[apFront] (0,-.07)--(.72,-.43);
        \draw[apRight] (0,-.07)--(-.65,-.36);
        \draw[apUp] (0,-.07)--(0,.98);
      \end{scope}%
    }
    \newcommand{\apTick}[2]{\draw[apRight,line width=1pt,line cap=round,line join=round]
      (#1-.09,#2)--(#1-.02,#2-.07)--(#1+.14,#2+.12);}
    \newcommand{\apWindow}[4]{%
      \draw[apInk!55,fill=white,rounded corners=1.3pt,line width=.45pt]
        (#1,#2) rectangle ++(#3,#4);
    }
    \begin{tikzpicture}[
      x=1cm,y=1cm,
      font=\rmfamily\fontsize{8}{9.5}\selectfont,
      text=apInk,
      line cap=round,line join=round,
      flow/.style={apInk!80,line width=.85pt,-{Stealth[length=1.8mm,width=1.3mm]}},
      frameflow/.style={apInk!80,line width=.65pt,-{Stealth[length=.85mm,width=.7mm]}},
      note/.style={font=\rmfamily\fontsize{7}{8.5}\selectfont,text=apMuted,
        align=center,inner xsep=0pt,inner ysep=1.2pt},
      panelnote/.style={note,text width=2.68cm},
      title/.style={font=\rmfamily\bfseries\fontsize{8.8}{10.2}\selectfont,
        align=left,text width=2.28cm,inner sep=0pt},
      small/.style={font=\rmfamily\fontsize{7}{8.6}\selectfont,
        align=center,inner xsep=0pt,inner ysep=1.2pt},
      cardcaption/.style={small,text width=2.48cm},
      proposal/.style={small,draw=apInk!22,fill=white,rounded corners=2pt,
        text width=2.54cm,minimum width=2.78cm,minimum height=.44cm},
      reviewlabel/.style={small,align=left,text width=1.95cm,anchor=west},
      outputlabel/.style={small,align=left,text width=1.68cm,anchor=west}
    ]
      \apPanel{0}{apBlue}
      \apPanel{3.5}{apSand}
      \apPanel{7.0}{apMint}
      \apPanel{10.5}{apLilac}
      \apPanel{14.0}{apTeal}
      \foreach \x/\n/\t in {0/1/Sources,3.5/2/Axis proposal,7/3/Human review,10.5/4/Propagation,14/5/Unified labels}{
        \node[circle,fill=apInk,text=white,inner sep=0pt,minimum size=4.6mm,
          font=\rmfamily\bfseries\fontsize{8}{8}\selectfont] at (\x+.34,-.42) {\n};
        \node[title,anchor=west] at (\x+.69,-.42) {\t};
      }
      \foreach \x in {0,3.5,7,10.5,14}{
        \draw[apInk!14,line width=.4pt] (\x+.22,-.82)--(\x+2.97,-.82);
      }
      \foreach \x in {3.2,6.7,10.2,13.7}{
        \draw[flow] (\x+.025,-3.59)--(\x+.275,-3.59);
      }

      \node[panelnote] at (1.60,-1.22) {Different sources,\\different native frames};
      \apWindow{.25}{-3.10}{2.70}{1.43}
      \begin{scope}[yshift=1.2mm]
        \apWindow{.45}{-2.70}{1.07}{.72}
        \draw[apInk!65,line width=.45pt] (.51,-2.57)--(.76,-2.28)--(.96,-2.48)--(1.10,-2.36)--(1.43,-2.62);
        \fill[apInk!45] (1.29,-2.14) circle (.065);
        \draw[apInk!50,line width=.4pt] (1.71,-2.07)--(2.67,-2.07)
          (1.71,-2.28)--(2.51,-2.28) (1.71,-2.49)--(2.67,-2.49);
      \end{scope}
      \node[cardcaption] at (1.60,-2.81) {RGB frames + poses};
      \apWindow{.25}{-4.79}{2.70}{1.43}
      \begin{scope}[shift={(.99,-3.91)}]\apChair{.50}\end{scope}
      \foreach \x in {1.75,2.14,2.53}{
        \draw[apInk!50,fill=apSand,line width=.4pt] (\x-.15,-4.14) rectangle ++(.30,.42);
        \draw[apInk!50,line width=.35pt] (\x-.09,-4.02)--(\x+.07,-3.82);
      }
      \node[cardcaption] at (1.60,-4.50) {Meshes + renders};
      \apWindow{.25}{-6.48}{2.70}{1.43}
      \begin{scope}[yshift=1.8mm]
        \draw[apInk!70,line width=.7pt] (1.59,-5.44) circle (.105);
        \draw[apInk!70,line width=.75pt] (1.59,-5.55)--(1.59,-5.91)
          (1.24,-5.62)--(1.59,-5.68)--(1.95,-5.60)
          (1.59,-5.91)--(1.33,-6.12) (1.59,-5.91)--(1.84,-6.12);
        \foreach \x/\y in {1.59/-5.68,1.24/-5.62,1.95/-5.60,1.59/-5.91,1.33/-6.12,1.84/-6.12}{
          \fill[apUp] (\x,\y) circle (.037);
        }
      \end{scope}
      \node[cardcaption] at (1.60,-6.19) {Bodies / landmarks};
      \node[panelnote] at (1.60,-6.88) {Map classes and\\conventions};

      \node[panelnote] at (5.10,-1.22) {Establish semantic\\front, up, and right};
      \begin{scope}[shift={(5.10,-2.91)}]\apChair{.94}\apAxes{.94}\end{scope}
      \node[small,text=apUp,anchor=south] at (5.10,-1.93) {up};
      \node[small,text=apFront,anchor=west] at (5.81,-3.34) {front};
      \node[small,text=apRight,anchor=east] at (4.42,-3.26) {right};
      \draw[apInk!20,line width=.4pt] (3.81,-3.96)--(6.40,-3.96);
      \foreach \y/\t in {-4.42/{Geometry + metadata},-5.05/{Body / landmark axes},-5.68/{Multi-view predictions}}{
        \node[proposal] at (5.10,\y) {\t};
      }
      \node[panelnote] at (5.10,-6.64) {Functional cues\\identify front when\\shape is ambiguous.};

      \node[panelnote] at (8.60,-1.22) {Inspect several views\\of the same identity};
      \apWindow{7.28}{-4.05}{2.64}{2.25}
      \path[fill=apInk!7] (7.30,-1.82) rectangle (9.90,-2.10);
      \foreach \x in {7.46,7.61,7.76}{\fill[apInk!35] (\x,-1.96) circle (.032);}
      \draw[apInk!20,line width=.4pt] (8.59,-2.23)--(8.59,-3.69);
      \begin{scope}[shift={(7.95,-2.91)}]\apChair{.53}\apAxes{.53}\end{scope}
      \begin{scope}[shift={(9.22,-2.91)},xscale=-1]\apChair{.53}\apAxes{.53}\end{scope}
      \node[small,text=apMuted] at (7.96,-3.70) {view 1};
      \node[small,text=apMuted] at (9.23,-3.70) {view 2};
      \apTick{7.59}{-4.54}
      \node[reviewlabel] at (7.87,-4.54) {Front and up};
      \apTick{7.59}{-5.10}
      \node[reviewlabel] at (7.87,-5.10) {Symmetry:\\order / type};
      \begin{scope}[shift={(7.55,-5.83)},rotate=-36]
        \path[draw=apInk!75,fill=apSand,line width=.55pt]
          (-.075,0)--(-.075,.48)--(.075,.48)--(.075,0)--(0,-.16)--cycle;
        \draw[apInk!60,line width=.4pt] (0,.02)--(0,.41);
      \end{scope}
      \node[reviewlabel] at (7.87,-5.67) {Correct or reject};
      \node[panelnote] at (8.60,-6.62) {Verify axes and\\symmetry separately.\\Continuous: $-1$};

      \node[panelnote] at (12.10,-1.22) {One identity,\\many labeled frames};
      \foreach \y/\label in {-3.11/{$t$},-4.68/{$t+1$},-6.25/{$t+2$}}{
        \apWindow{10.88}{\y}{2.44}{1.27}
        \node[small,anchor=north east,text=apMuted] at (13.21,\y+1.18) {\label};
      }
      \begin{scope}[shift={(11.91,-2.43)}]\apChair{.49}\apAxes{.49}\end{scope}
      \begin{scope}[shift={(12.05,-4.00)},xscale=.78]\apChair{.49}\apAxes{.49}\end{scope}
      \begin{scope}[shift={(12.13,-5.57)},xscale=-1]\apChair{.49}\apAxes{.49}\end{scope}
      \draw[frameflow] (12.10,-3.15)--(12.10,-3.37);
      \draw[frameflow] (12.10,-4.72)--(12.10,-4.94);
      \node[panelnote] at (12.10,-6.77) {Apply source poses\\or reviewed\\keyframe corrections};

      \node[panelnote] at (15.60,-1.22) {Check geometry, labels,\\and projected axes};
      \apWindow{14.41}{-4.40}{2.39}{2.57}
      \draw[apInk!30,line width=.4pt] (14.65,-2.17)--(16.50,-2.17);
      \foreach \y/\t in {-2.57/Orientation,-3.14/Symmetry,-3.71/{Boxes + tracks}}{
        \apTick{14.72}{\y}
        \node[outputlabel] at (14.95,\y) {\t};
      }
      \node[panelnote] at (15.60,-4.98) {Consistent orientations\\across objects and frames};
      \node[small,fill=white,draw=apInk!30,rounded corners=2pt,
        text width=1.92cm,minimum width=2.22cm,minimum height=.43cm] at (15.60,-5.88) {Training};
      \node[small,fill=white,draw=apInk!30,rounded corners=2pt,
        text width=1.92cm,minimum width=2.22cm,minimum height=.43cm] at (15.60,-6.47) {Evaluation};

      \draw[apMuted,dashed,line width=.65pt,-{Stealth[length=1.5mm,width=1.1mm]}]
        (1.60,-7.41)--(1.60,-7.91)--(15.60,-7.91)--(15.60,-7.43);
      \node[note,fill=white,inner xsep=3mm,inner ysep=1mm] at (8.60,-7.91)
        {Static object + camera poses $\longrightarrow$ relative rotation only};
    \end{tikzpicture}
    \endgroup
  }
  \caption{\textbf{Semantic orientation annotation.}
Geometry, metadata, anatomical landmarks, and multi-view predictions
provide axis proposals for human review. Verified axes and symmetry
are propagated through source poses or reviewed keyframes.
We then check the rotations and their projected axes.
Red, green, and blue denote front, right, and up.
The dashed path derives temporal rotations from camera poses observing
static objects, without an absolute semantic frame.}
  \label{fig:annotation_pipeline}
\end{figure*}

Native 3D poses often rely on mesh or box axes rather than semantic facing directions.
Our annotation pipeline in Fig.~\ref{fig:annotation_pipeline} assigns a shared semantic frame accounting for source camera conventions and handedness, verifies it across views, and supervises only supported angular components.

\subsection{Shared orientation convention}
\label{sec:annotation:convention}

\parhead{Semantic axes.}
We use a right-handed object frame with $+X$ right, $+Y$ up, and $+Z$ front ($\mathbf r=\mathbf u\times\mathbf f$, right as seen facing the front), where front is defined by appearance or function (e.g., chair seat opening, tool working end, vehicle heading, or animal facing direction) rather than bounding-box extent. For articulated subjects, a body or root frame defines global orientation without treating limbs as rigid.

\smallskip
\parhead{Coordinate conversion.}
Composing object $n$'s semantic basis $B_n$ in its native frame with the released source-to-camera rotation $R^{\mathrm{src}}_{t,n}$ (converted to OpenCV camera coordinates: $+x$ right, $+y$ down, $+z$ forward) yields
\begin{equation}
 R^{\mathrm{ego}}_{t,n}=R^{\mathrm{src}}_{t,n} B_n.
 \label{eq:annotation:compose}
\end{equation}
The columns of $R^{\mathrm{ego}}$ specify right, up, and front in camera coordinates, parameterized by azimuth $a$, elevation $e$, and roll $r$ as
\begin{equation}
 \begin{aligned}
 R(a,e,r)&=Q R_z(r)R_x(e)R_y(a),\\
 Q&=\operatorname{diag}(1,-1,-1),
 \end{aligned}
 \label{eq:annotation:aer}
\end{equation}
where zero angles correspond to an upright object facing the camera.

\smallskip
\parhead{Allocentric targets and label validity.}
For training, we remove the horizontal viewing-ray azimuth from camera-frame translation $\mathbf t=(t_x,t_y,t_z)^\top$ ($t_z>0$):
\begin{equation}
 \begin{aligned}
 \theta_{\mathrm{ray}}&=\operatorname{atan2}(t_x,t_z),\\
 R^{\mathrm{allo}}&=R_y(-\theta_{\mathrm{ray}})R^{\mathrm{ego}}.
 \end{aligned}
 \label{eq:annotation:allo}
\end{equation}
Camera-frame rotations $R^{\mathrm{ego}}$ are retained for axis projection and temporal rotation. Losses supervise only annotated components (e.g., azimuth only for heading-only sources).

\subsection{Proposing axes from available evidence}
\label{sec:annotation:stages}

Axis proposals follow each source's available evidence: for synthetic scenes and pose-annotated objects (CAD models or scans), semantic axes are defined per asset and propagated via known poses. For humans and animals, body models or anatomical landmarks define global orientation. For driving scenes, calibrated box headings supply valid angles. For relative-only sources, camera poses observing static objects yield relative rotations without an absolute frame. Appearance and functional cues (e.g., chair backrests or cabinet doors) resolve ambiguities, and for multi-view rendered collections lacking semantic axes, Qwen3-VL-32B-Instruct proposes front and up directions checked for cross-view agreement and manually verified before use.

\subsection{Human verification and symmetry}
\label{sec:annotation:review}

Reviewers inspect projected axes per object across views, correcting misaligned directions and rejecting unresolved instances. Rotational symmetry about the up axis is annotated separately from metadata, geometry, and appearance cues (e.g., handles or labels) as $\alpha=0$ (asymmetric, equivalence set $C_1$), $\alpha=k>1$ ($k$-fold, $C_k$), or $\alpha=-1$ (continuous up-axis symmetry).

\subsection{Temporal propagation}
\label{sec:annotation:effort}

For pose-annotated data, Eq.~\eqref{eq:annotation:compose} propagates the verified basis $B_n$ across frames and shared object assets. Articulated and driving sequences likewise reuse their verified body or heading convention without per-frame labeling. When source poses are unavailable, reviewers correct predicted keyframes and interpolate smoothly in rotation space while checking consistency with visible motion.

\subsection{Annotation validation}
\label{sec:annotation:validation}

We verify rotation-matrix orthonormality and visually inspect projected axes across representative frames and sequences to catch frame or temporal errors. Each annotation records a box, semantic orientation, symmetry, and track when available, supervising only verified components. Sequences lacking an absolute frame still supply relative temporal rotations when camera motion is known.

\section{Implementation Details}
\label{supp:implementation}

\parhead{Optimization and sampling.}
We train pretrained \vggtomega{} together with our decoder, prediction heads, and Anchored Orientation Synchronization graph network jointly end-to-end using the hyperparameters in Table~\ref{supp:tab:implementation}. Window length $K\in\{2,\dots,6\}$ is shared within each batch.

\parhead{Input augmentation.}
Frames are resized to a 512-pixel long side with aspect ratio preserved and padded to multiples of the 16-pixel patch size. With probability $0.8$, bounding boxes undergo uniform center and scale jitter up to $\pm 5\%$ inside the image. With probability $0.3$ per object, a random-color rectangle covering 5--15\% of the box (aspect ratio $[0.5,2]$) masks one frame, sampled independently of Holistic Orientation Reasoning feature masking.

\begin{table}[!t]
\centering
\caption{\textbf{Training and inference settings.}
Video batches contain $K$-frame windows, and pair batches contain two views of the same object.}
\label{supp:tab:implementation}
\resizebox{\linewidth}{!}{%
\begin{tabular}{lr}
\toprule
Setting & Value \\
\midrule
Initialization & VGGT-$\Omega$ 1B~\cite{wang2026vggtomega} \\
Optimizer & AdamW~\cite{loshchilov2019adamw} \\
Backbone / Decoder LR & $10^{-5}$ / $8\times10^{-4}$ \\
Learning-rate schedule & Cosine Annealing~\cite{loshchilov2017sgdr} \\
Weight decay / Grad.\ clip & 0.05 / 1.0 \\
\midrule
Hardware & 64 A100 GPUs (40\,GB) \\
Training steps & 20,000 \\
Batch size & 4 windows / GPU (256 global) \\
Video window length & $K\sim\mathcal U\{2,3,4,5,6\}$ \\
Maximum objects per window & 100 \\
Temporal spacing & 0.15--1.0\,s \\
\midrule
Image resolution & 512 long side (16-px aligned) \\
Box jitter & $p=0.8$, 5\% shift / $\pm5$\% scale \\
Region masking & $p=0.30$, 5--15\% box area \\
Video inference window & $K=6$ \\
\bottomrule
\end{tabular}}
\end{table}

\begin{table*}[!t]
\centering
\caption{\textbf{Zero-shot relative rotation estimation.}
Low- and large-angle pair results reporting median geodesic error (Med, $^\circ$) and accuracy (Acc@30, Acc@15, \%). Best results are in \textbf{bold}.}
\renewcommand{\arraystretch}{1.1}
\setlength\tabcolsep{2pt}

\resizebox{\linewidth}{!}{%
\begin{tabular}{l*{21}{c}}
\toprule
\multirow{2}{*}{Model}
 & \multicolumn{3}{c}{\textbf{OnePose++}}
 & \multicolumn{3}{c}{\textbf{OnePose}}
 & \multicolumn{3}{c}{\textbf{YCB-Video}}
 & \multicolumn{3}{c}{\textbf{LINEMOD}}
 & \multicolumn{3}{c}{\textbf{HomebrewedDB}}
 & \multicolumn{3}{c}{\textbf{PhoCaL}}
 & \multicolumn{3}{c}{\textbf{HANDAL}} \\
\cmidrule(lr){2-4}
\cmidrule(lr){5-7}
\cmidrule(lr){8-10}
\cmidrule(lr){11-13}
\cmidrule(lr){14-16}
\cmidrule(lr){17-19}
\cmidrule(lr){20-22}
 & Med$\downarrow$ & Acc@30$\uparrow$ & Acc@15$\uparrow$
 & Med$\downarrow$ & Acc@30$\uparrow$ & Acc@15$\uparrow$
 & Med$\downarrow$ & Acc@30$\uparrow$ & Acc@15$\uparrow$
 & Med$\downarrow$ & Acc@30$\uparrow$ & Acc@15$\uparrow$
 & Med$\downarrow$ & Acc@30$\uparrow$ & Acc@15$\uparrow$
 & Med$\downarrow$ & Acc@30$\uparrow$ & Acc@15$\uparrow$
 & Med$\downarrow$ & Acc@30$\uparrow$ & Acc@15$\uparrow$ \\
\midrule

\multicolumn{22}{c}{
  \textit{Low-Angle Sampling
  (Average rotation angle: $14.9^\circ$)}
} \\
\midrule

Gen6D
 & 35.4 & 41.1 & 15.8
 & 17.8 & 89.3 & 38.9
 & 54.5 & 23.2 & 7.7
 & 44.9 & 36.4 & 9.6
 & 13.6 & 94.5 & 56.3
 & 13.1 & 93.7 & 58.4
 & 13.2 & 90.5 & 57.1 \\

LoFTR
 & 9.0 & 89.1 & 70.3
 & 4.4 & 96.3 & 91.8
 & 19.5 & 68.6 & 47.8
 & 33.0 & 56.2 & 32.4
 & 9.2 & 88.5 & 65.0
 & \textbf{4.5} & 91.0 & 77.9
 & 5.1 & 88.7 & 75.8 \\

POPE
 & 6.3 & 89.6 & 72.8
 & \textbf{2.2} & 96.2 & 91.1
 & 13.9 & 80.1 & 54.4
 & 15.7 & 77.0 & 48.3
 & 12.8 & 86.1 & 56.5
 & 9.1 & 86.7 & 64.8
 & 10.9 & 84.1 & 60.9 \\

OriAny.V2
 & 6.2 & \textbf{99.7} & 96.6
 & 6.8 & 99.7 & \textbf{95.7}
 & \textbf{6.1} & 91.6 & \textbf{86.4}
 & \textbf{7.8} & 98.1 & \textbf{89.7}
 & 6.7 & 99.7 & 95.5
 & 7.4 & 98.2 & 89.7
 & 7.4 & 99.4 & 88.8 \\

\textbf{\model{}}
 & \textbf{5.4} & \textbf{99.7} & \textbf{97.6}
 & 5.8 & \textbf{99.9} & 95.1
 & 6.8 & \textbf{98.3} & 81.8
 & 8.5 & \textbf{99.0} & 84.9
 & \textbf{3.4} & \textbf{99.9} & \textbf{99.8}
 & 4.6 & \textbf{98.7} & \textbf{94.8}
 & \textbf{4.2} & \textbf{99.9} & \textbf{98.8} \\

\midrule
\multicolumn{22}{c}{
  \textit{Large-Angle Sampling
  (Average rotation angle: $78.2^\circ$)}
} \\
\midrule

Gen6D
 & 84.5 & 21.1 & 8.1
 & 56.1 & 32.3 & 14.4
 & 33.3 & 47.0 & 28.3
 & 89.6 & 13.4 & 3.6
 & 69.6 & 27.5 & 13.9
 & 67.9 & 28.1 & 14.7
 & 64.1 & 27.7 & 14.3 \\

LoFTR
 & 89.3 & 25.1 & 22.0
 & 64.5 & 41.8 & 40.3
 & 31.2 & 49.1 & 37.2
 & 102.1 & 12.3 & 6.9
 & 82.2 & 24.9 & 17.5
 & 76.0 & 27.5 & 22.4
 & 80.0 & 29.5 & 23.6 \\

POPE
 & 88.2 & 25.6 & 19.8
 & 45.7 & 45.1 & 37.3
 & 41.9 & 40.9 & 27.2
 & 98.0 & 10.3 & 4.3
 & 77.8 & 25.6 & 15.1
 & 74.7 & 25.6 & 17.3
 & 80.6 & 27.0 & 15.9 \\

OriAny.V2
 & 12.8 & 85.5 & 58.8
 & 11.7 & 86.7 & 63.4
 & \textbf{15.8} & 61.2 & \textbf{48.7}
 & \textbf{28.8} & \textbf{51.6} & \textbf{28.3}
 & 15.0 & 76.4 & 50.1
 & 72.0 & 35.1 & 29.7
 & 20.5 & 63.1 & 39.7 \\

\textbf{\model{}}
 & \textbf{9.1} & \textbf{95.4} & \textbf{78.8}
 & \textbf{9.2} & \textbf{98.2} & \textbf{79.8}
 & 17.3 & \textbf{63.2} & 47.1
 & 38.0 & 44.2 & 23.0
 & \textbf{10.6} & \textbf{83.9} & \textbf{64.7}
 & \textbf{45.2} & \textbf{43.6} & \textbf{35.4}
 & \textbf{18.7} & \textbf{67.1} & \textbf{42.2} \\

\bottomrule
\end{tabular}
}

\label{tab:rotation}
\label{tab:relative_orientation_results}
\end{table*}

\subsection{Temporal 3D Point Alignment Details}
\label{supp:method}

To compute $\mathcal{L}_{\mathrm{align}}$ in Eq.~\eqref{eq:point_alignment} (\cref{sec:orientation_rel}), predicted rotations and back-projected point sets must share the same coordinate frame. Our semantic axes are $+X$ right, $+Y$ up, and $+Z$ front, with object-to-camera rotation $R=Q R_z(r)R_x(e)R_y(a)$ and $Q=\operatorname{diag}(1,-1,-1)$ as in Eq.~\eqref{eq:annotation:aer}. For two ordered frames $s<t$ of window $\vwindow$, the temporal relative-rotation head predicts the camera-frame rotation $\hat{R}^{l}_{s\to t}$ of object $l$, while $X^{l}_{s}$ and $X^{l}_{t}$ are centered and scale-normalized point sets back-projected from the frozen pretrained \vggtomega{} depth head. Let $A_s, A_t$ denote orthogonal viewing-ray alignments (reducing to $I$ when omitted). The aligned point-set transformation then uses $A_t Q\hat{R}^{l}_{s\to t}Q^\top A_s^\top$ (or $Q\hat{R}^{l}_{s\to t}Q^\top$ without ray alignment). Centering and normalization reduce translation and scale differences, though partial visibility can shift point-set centers. We apply $\mathcal{L}_{\mathrm{align}}$ only to objects with a finite symmetry order $\alpha^{l}$, since continuous-symmetry objects have rotation-invariant geometry about their up axis.

\subsection{Training Supervision Details}
\label{supp:heads}

For each object $l$ in frame $j$ of window $\vwindow$, the orientation, symmetry, and temporal relative-rotation heads read their dedicated tokens from the post-context features $\hat{O}^{l}_{\vwindow,j}\in\mathbb{R}^{18\times d}$ (Eq.~\eqref{eq:holistic}). The orientation head predicts $\bm q^{l}_{\vwindow,j}$ over $360$, $180$, and $360$ one-degree bins for azimuth, elevation, and roll, and the symmetry head predicts the rotational symmetry order $\alpha^{l}$ about the up axis. For ordered frame pairs $s<t$ within $\vwindow$, the temporal relative-rotation head uses source and target role embeddings on the relative-rotation tokens to predict $\hat{R}^{l}_{s\to t}$ (as sine--cosine angle pairs) and confidence $\hat{c}^{l}_{s,t}\in[0,1]$ (\cref{sec:orientation_rel}). Separately, the auxiliary camera head reads the camera token $C_{\vwindow,j}\in\mathbb{R}^{1\times d}$ from Eq.~\eqref{eq:video_encoding} (initialized from \vggtomega{}'s camera token and pretrained head) to predict camera extrinsics and intrinsics for $\mathcal{L}_{\mathrm{cam}}$. The point sets $X^{l}_{s}, X^{l}_{t}$ for $\mathcal{L}_{\mathrm{align}}$ still use cached depth from the frozen pretrained \vggtomega{} head.

In the joint objective of Eq.~\eqref{eq:total_loss} (\cref{sec:training}), we set $\lambda_{\mathrm{align}}=0.1$. Specifically, $\mathcal{L}_{\mathrm{ori}}$ minimizes cross-entropy on $\bm q^{l}_{\vwindow,j}$ over all symmetry-equivalent orientations and valid angular components, $\mathcal{L}_{\mathrm{sym}}$ applies cross-entropy to $\alpha^{l}$, and $\mathcal{L}_{\mathrm{rel}}$ applies Smooth-L1 regression to the sine--cosine predictions of $\hat{R}^{l}_{s\to t}$ while training $\hat{c}^{l}_{s,t}$ to predict its error. Masked objects in Eq.~\eqref{eq:holistic} receive the exact same object-level losses as unmasked objects. $\mathcal{L}_{\mathrm{sync}}$ supervises the Anchored Orientation Synchronization graph network (\cref{sec:orientation_sync}), jointly training its logit refinement, coarse azimuth shift, and edge attention under the energy of Eq.~\eqref{eq:sync_energy}, and $\mathcal{L}_{\mathrm{cam}}$ provides geodesic supervision on relative camera rotations. Each training sample ($K$-frame video window, view pair, or camera-annotated sequence) is supervised only with the losses whose ground-truth labels it provides: $\mathcal{L}_{\mathrm{ori}}$ and $\mathcal{L}_{\mathrm{sym}}$ on annotated objects, $\mathcal{L}_{\mathrm{rel}}$ and $\mathcal{L}_{\mathrm{align}}$ on paired/tracked finite-symmetry objects, $\mathcal{L}_{\mathrm{sync}}$ on multi-frame windows, and $\mathcal{L}_{\mathrm{cam}}$ on camera-annotated sequences.

\section{Evaluation Datasets}
\label{supp:evaluation}

Table~\ref{tab:evaluation_dataset_stats} summarizes our evaluation suite: nine image benchmarks (106.2K frames, 354.2K annotations; ImageNet3D is evaluated on its held-out split), nine video benchmarks in \benchmark{} (2,154 real sequences, 557.1K frames, 702.6K annotations, 19 consolidated fine classes), seven relative-rotation benchmarks (19,149 low-angle and 14,194 large-angle pairs), and Omni6DPose for rotational symmetry (419 examples, 141 classes).

\parhead{Image and video orientation.}
Following Orient Anything~\cite{wang2025orientanything,wang2025orientanythingv2}, we evaluate target bounding boxes while passing the full frame so \model{} preserves scene context, using the semantic axes in Appendix~\ref{sec:annotation:convention}. Video evaluation additionally supplies object tracks under the joint consistency metrics CMed and CAcc@15 (Sec.~\ref{sec:metrics}).

\smallskip
\parhead{Relative rotation and symmetry.}
Low-angle evaluation on LINEMOD, YCB-Video, OnePose, and OnePose++ uses official POPE pairs, while large-angle and remaining pairs (Table~\ref{supp:tab:relative_eval}) are sampled across the seven datasets. Omni6DPose evaluates four up-axis symmetry classes: asymmetric, two-fold, four-fold, and continuous.

\section{Zero-shot Rotation Estimation}
\label{supp:rotation_estimation}

We evaluate the temporal head's pairwise relative-rotation predictions on seven datasets against Gen6D, LoFTR, POPE, and OriAny.V2 in Table~\ref{tab:rotation}, reporting dataset means for low-angle ($14.9^\circ$ mean) and large-angle ($78.2^\circ$ mean) pairs.

\parhead{Low-angle pairs.}
\model{} reaches 98.3--99.9\% Acc@30 across all seven datasets, increasing mean Acc@30 from 98.06\% (OriAny.V2) to 99.34\% ($+1.29$ points), mean Acc@15 from 91.77\% to 93.26\%, and reducing mean median error from $6.91^\circ$ to $5.53^\circ$.

\parhead{Large-angle pairs.}
\model{} improves on six of seven datasets, raising mean Acc@30 from 65.66\% (OriAny.V2) to 70.80\% ($+5.14$ points) and mean Acc@15 from 45.53\% to 53.00\%, while cutting mean median error from $25.23^\circ$ to $21.16^\circ$. Gains are largest on OnePose++ (85.5\% to 95.4\%) and OnePose (86.7\% to 98.2\%), with LINEMOD as the only exception (44.2\% vs.\ 51.6\% for OriAny.V2).
\section{Zero-shot Symmetry Recognition}
\label{supp:symmetry_recognition}

\begin{table}[!htbp]
\centering
\caption{\textbf{Zero-shot symmetry recognition.}
Four-class accuracy (\%) on Omni6DPose for rotational symmetry about
the canonical up axis.}
\small
\setlength{\tabcolsep}{3pt}
\renewcommand{\arraystretch}{1.1}
\begin{tabular}{lc}
\toprule
\textbf{Method} & \textbf{Omni6DPose Acc$\uparrow$} \\
\midrule
Random & 25.0 \\
Qwen2.5-VL-72B & 55.8 \\
Gemini 2.5 Pro & 44.4 \\
GPT-4o & 62.5 \\
OpenAI o3 & 53.7 \\
OriAny.V2 & 65.2 \\
\model{} & \textbf{71.4} \\
\bottomrule
\end{tabular}
\label{tab:symmetry}
\end{table}

We evaluate zero-shot four-class up-axis symmetry recognition (asymmetric, two-fold, four-fold, and continuous) on Omni6DPose (see Table~\ref{tab:symmetry}).
\model{} reaches \textbf{71.4\%} accuracy, outperforming OriAny.V2 (65.2\%) by 6.2 percentage points and the strongest VLM baseline (GPT-4o at 62.5\%) by 8.9 points.

\section{Detector and Tracker Prompting}
\label{supp:detector_tracker_prompting}

\begin{table*}[t]
\centering
\caption{\textbf{Orientation estimation with detected boxes and tracks.}
Grounding DINO (Tiny)~\cite{liu2024groundingdino} and ByteTrack~\cite{zhang2022bytetrack} provide detected prompts.
Both settings use window length $K=6$ on the same matched objects and report CMed ($^\circ$) and CAcc@30 (\%, consistent accuracy at $\tau=30^\circ$, Sec.~\ref{sec:metrics}).
Missed is $100-\mathrm{Recall}$, tracks per GT track measures fragmentation, $\dagger$ marks yaw-only evaluation.}
\label{supp:tab:detector_tracker_prompting}
\small
\setlength{\tabcolsep}{4pt}
\renewcommand{\arraystretch}{1.13}
\begin{tabularx}{\textwidth}{lccc>{\centering\arraybackslash}X>{\centering\arraybackslash}Xc}
\toprule
\multirow{2}{*}{Dataset} & \multirow{2}{*}{GT instances} & \multirow{2}{*}{Recall (\%)} & \multirow{2}{*}{Missed (\%)}
& Detected boxes / tracks & GT boxes / tracks & Tracks per \\
& & & & CMed / CAcc@30 & CMed / CAcc@30 & GT track \\
\midrule
3DPW & 35,515 & 98.98 & 1.02 & 9.47 / 93.91 & 9.38 / 93.82 & 5.32 \\
EgoBody & 63,600 & 96.70 & 3.30 & 17.04 / 81.36 & 17.09 / 81.24 & 1.52 \\
PFERD & 77,684 & 99.04 & 0.96 & 18.24 / 76.24 & 18.28 / 76.35 & 1.42 \\
3DDogs-Lab & 1,046 & 99.43 & 0.57 & 15.86 / 91.00 & 15.87 / 92.56 & 1.15 \\
nuScenes$^\dagger$ & 137,283 & 56.47 & 43.53 & 4.75 / 84.88 & 4.28 / 90.74 & 3.26 \\
ONCE$^\dagger$ & 28,440 & 32.59 & 67.41 & 3.63 / 92.64 & 3.67 / 94.26 & 1.47 \\
A2D2 & 9,839 & 89.70 & 10.30 & 9.11 / 98.24 & 9.14 / 98.50 & 1.06 \\
DAIR-V2X$^\dagger$ & 78,095 & 82.12 & 17.88 & 7.39 / 62.98 & 7.34 / 63.48 & 2.67 \\
Objectron & 271,128 & 88.27 & 11.73 & 12.61 / 70.48 & 12.67 / 70.37 & 2.99 \\
\midrule
Mean & -- & 82.59 & 17.41 & 10.90 / 83.53 & 10.86 / 84.59 & -- \\
\bottomrule
\end{tabularx}
\end{table*}

\begin{table*}[t]
  \centering
  \small
  \setlength{\tabcolsep}{4pt}
  \caption{\textbf{Spatial reasoning with orientation cues.}
  Accuracy (\%) for frozen VLMs.}
  \label{tab:vlm_cues}
  \begin{tabular}{llccccccc}
    \toprule
    \multirow{3}{*}{VLM} & \multirow{3}{*}{Cue} & \multicolumn{3}{c}{3DSR-Bench} & \multicolumn{4}{c}{DSI-Bench (group-wise)} \\
    \cmidrule(lr){3-5}\cmidrule(lr){6-9}
    & & Orient. & \multirow{2}{*}{Orientation} & Multi- & Obj. & Cam. & Cam. & \multirow{2}{*}{Distance} \\
    & & (7 sub.) & & object & motion & side & motion & \\
    \midrule
    \multirow{3}{*}{\shortstack[l]{Qwen3-VL-8B\\Thinking}}
      & No cues   & 40.57 & 39.29 & 46.52 & 7.43  & 24.71 & 13.09 & 63.77 \\
      & OriAny.V2 & 54.57 & 60.23 & \textbf{51.39} & 10.56 & 34.12 & 12.97 & 51.45 \\
      & \model{}  & \textbf{57.85} & \textbf{72.30} & 48.14 & \textbf{11.34} & \textbf{55.29} & \textbf{35.56} & \textbf{68.12} \\
    \midrule
    \multirow{3}{*}{\shortstack[l]{Qwen3-VL-32B\\Thinking}}
      & No cues   & 46.30 & 43.92 & 52.03 & 10.56 & 18.82 & 17.07 & 68.12 \\
      & OriAny.V2 & 61.46 & 62.64 & 60.57 & 14.21 & 41.18 & 15.66 & 62.32 \\
      & \model{}  & \textbf{67.94} & \textbf{74.52} & \textbf{63.24} & \textbf{18.12} & \textbf{56.47} & \textbf{34.66} & \textbf{75.36} \\
    \midrule
    \multirow{3}{*}{InternVL3.5-38B}
      & No cues   & 31.73 & 29.05 & 38.62 & 11.34 & 24.71 & 9.24  & 57.25 \\
      & OriAny.V2 & 49.21 & 49.61 & 49.36 & 15.38 & 25.88 & 12.32 & 53.62 \\
      & \model{}  & \textbf{55.19} & \textbf{60.52} & \textbf{51.74} & \textbf{15.51} & \textbf{42.35} & \textbf{29.91} & \textbf{63.77} \\
    \bottomrule
  \end{tabular}
\end{table*}

\begin{figure}[t]
    \centering
    \includegraphics[width=\linewidth]{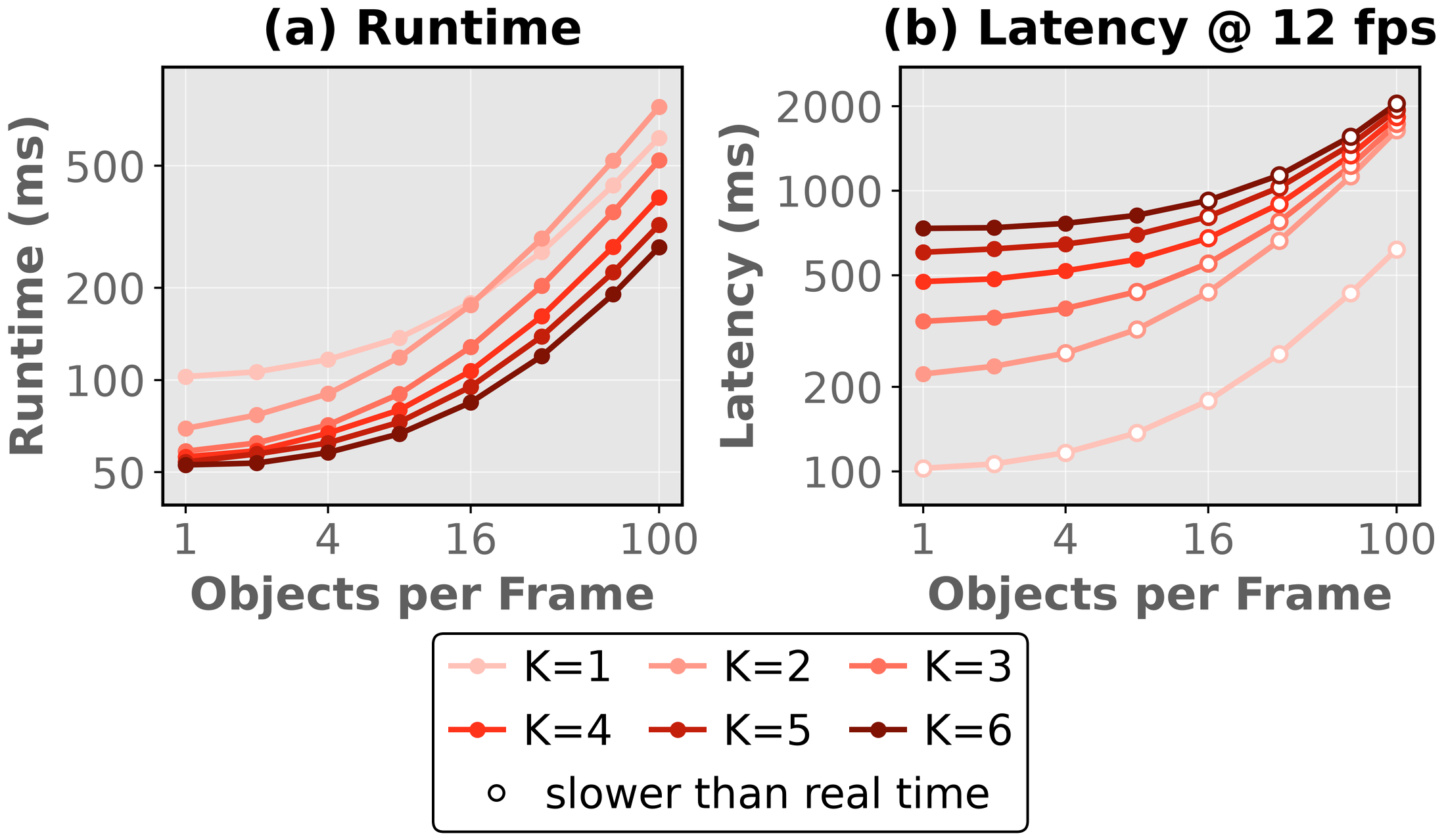}
    \caption{\textbf{Runtime and latency for non-overlapping windows.}
    (a) GPU runtime per frame for window lengths $K=1$ to $6$.
    (b) Nominal first-frame latency at 12\,fps, computed from measured
    runtimes. Hollow markers indicate settings slower than the camera
    frame rate.}
    \label{fig:runtime_latency_window_sweep}
\end{figure}

While \benchmark{} uses annotated boxes and tracks to isolate orientation from localization, we also test end-to-end prompting with Grounding DINO (Tiny)~\cite{liu2024groundingdino} and ByteTrack~\cite{zhang2022bytetrack} while keeping \model{} and $K=6$ fixed.

\parhead{Protocol.}
Detections prompted by dataset category names are matched to annotated instances at $\mathrm{IoU} \ge 0.5$ under the camera-facing protocol (Sec.~\ref{sec:setup}). Table~\ref{supp:tab:detector_tracker_prompting} compares detected and GT prompts on this shared matched subset and reports detection coverage separately.

\parhead{Orientation accuracy.}
Across the nine datasets, detected prompts achieve $10.90^\circ$ mean CMed and $83.53\%$ mean CAcc@30 versus $10.86^\circ$ and $84.59\%$ for GT prompts, a modest $1.07$-point drop ($<0.2$ points on Objectron, $5.86$ points at most on nuScenes). Even on 3DPW with $5.32$ predicted tracks per GT track, CAcc@30 matches GT prompts ($93.91\%$ vs.\ $93.82\%$), showing robustness to realistic detector and tracker noise.

\parhead{Detection coverage.}
Mean detector recall is $82.59\%$ ($17.41\%$ missed), with the highest miss rates on ONCE ($67.41\%$) and nuScenes ($43.53\%$). Because matched-object orientation scores reflect successfully localized instances, they must be compared against GT prompts on the exact same matched subset.

\section{Runtime and Window Size}
\label{sec:runtime-cost}

\parhead{Runtime and window sweep.}
\label{sec:window-ablation}
We benchmark runtime from decoded RGB frames on an NVIDIA A100 GPU (40\,GB) at batch size 1 (excluding model loading and image decoding), averaging three warmed-up repeats on consecutive frames. Using non-overlapping windows of length $K$, KV caching, and Anchored Orientation Synchronization, \model{} encodes each frame once, keeping runtime between roughly 50 and 260\,ms from 1 to 100 objects, well below both baselines on crowded frames as can be seen in Fig.~\ref {fig:runtime_and_window_size}\hyperref[fig:runtime_and_window_size]{(a)}, while Fig.~\ref{fig:runtime_and_window_size}\hyperref[fig:runtime_and_window_size]{(b)} shows that adding a second frame gives the largest gain, with smaller gains thereafter and peak CAcc@15 at $K=6$.

\parhead{First-frame latency.}
For non-overlapping $K$-frame windows at camera rate $f$ and GPU runtime $r$ per frame, nominal first-frame latency is $L=(K-1)/f+Kr$ (Fig.~\ref{fig:runtime_latency_window_sweep}). At 12\,fps with one object, latency increases from 103\,ms ($K=1$) to 734\,ms ($K=6$), though $K=1$ cannot keep up with 12\,fps (hollow markers mark $r>1/f$). At $K=6$, \model{} sustains 12\,fps up to eight objects ($84.4$\,ms per frame at 16 objects vs.\ the $83.3$\,ms budget), delivering the lowest per-frame runtime and highest CAcc@15 at the cost of a higher initial delay.

\section{Spatial Reasoning Additional Results}
\label{sec:supp_vlm}

\parhead{Setup.}
We evaluate three frozen reasoning VLMs: Qwen3-VL-8B-Thinking, Qwen3-VL-32B-Thinking~\cite{bai2025qwen3vl} (temperature 1.0, top-$k=20$), and InternVL3.5-38B~\cite{wang2025internvl35} (model-card reasoning prompt, temperature 0.6, top-$k=50$), all decoded with top-$p=0.95$ and up to 4,096 tokens without fine-tuning. For each image or video, we describe all queried objects in a shared prompt comparing \emph{No cues}, \emph{OriAny.V2}~\cite{wang2025orientanythingv2}, and \emph{\model{}} under identical boxes, tracks, and text formatting, with \model{} also supplying temporal and camera cues on videos.

\smallskip
\parhead{3DSR-Bench.}
Across 5,157 real-image groups under CircularEval and FlipEval (requiring correctness over all option orders and horizontal flips)~\cite{ma20253dsrbench}, Qwen2.5-VL-7B~\cite{bai2025qwen25vl} localizes objects while \model{} predicts facing directions, camera-facing sides, pairwise object-relative relations, and inter-object angles. We report Orientation, Multi-object, and seven orientation subtypes (in front of, on the left, viewpoint, multi-object facing, viewpoint towards object, parallel, same direction).

\smallskip
\parhead{DSI-Bench.}
DSI-Bench~\cite{zhang2025dsibench} contains 1,769 questions over four video variants (original, flipped, time-reversed, and both), requiring at least three correct answers and grouped into object motion relative to facing (767), camera side (85), camera motion (779), and distance (138). Using Grounding DINO (Tiny)~\cite{liu2024groundingdino} and ByteTrack~\cite{zhang2022bytetrack}, \model{} processes six-frame windows with KV caching while the VLM receives 8 frames and textual facing trajectories, pairwise rotations, camera-facing side, and camera motion (rotations below $25^\circ$ for objects and $5^\circ$ for cameras are marked as no clear rotation).

\smallskip
\parhead{Results.}
In Table~\ref{tab:vlm_cues}, \model{} boosts 3DSR-Bench Orientation accuracy over \emph{No cues} by 33.0, 30.6, and 31.5 points on Qwen3-VL-8B, Qwen3-VL-32B, and InternVL3.5-38B, outperforming OriAny.V2 by 12.1, 11.9, and 10.9 points (with only Qwen3-VL-8B Multi-object favoring OriAny.V2 by 3.3 points). On DSI-Bench, \model{} improves every group across all VLMs, especially camera side and camera motion, though object motion relative to facing remains hard (11.34--18.12\%) because facing/turning cues omit translation after time reversal.

\begin{figure*}[p]
  \centering
  \includegraphics[width=\textwidth,height=0.88\textheight,keepaspectratio]{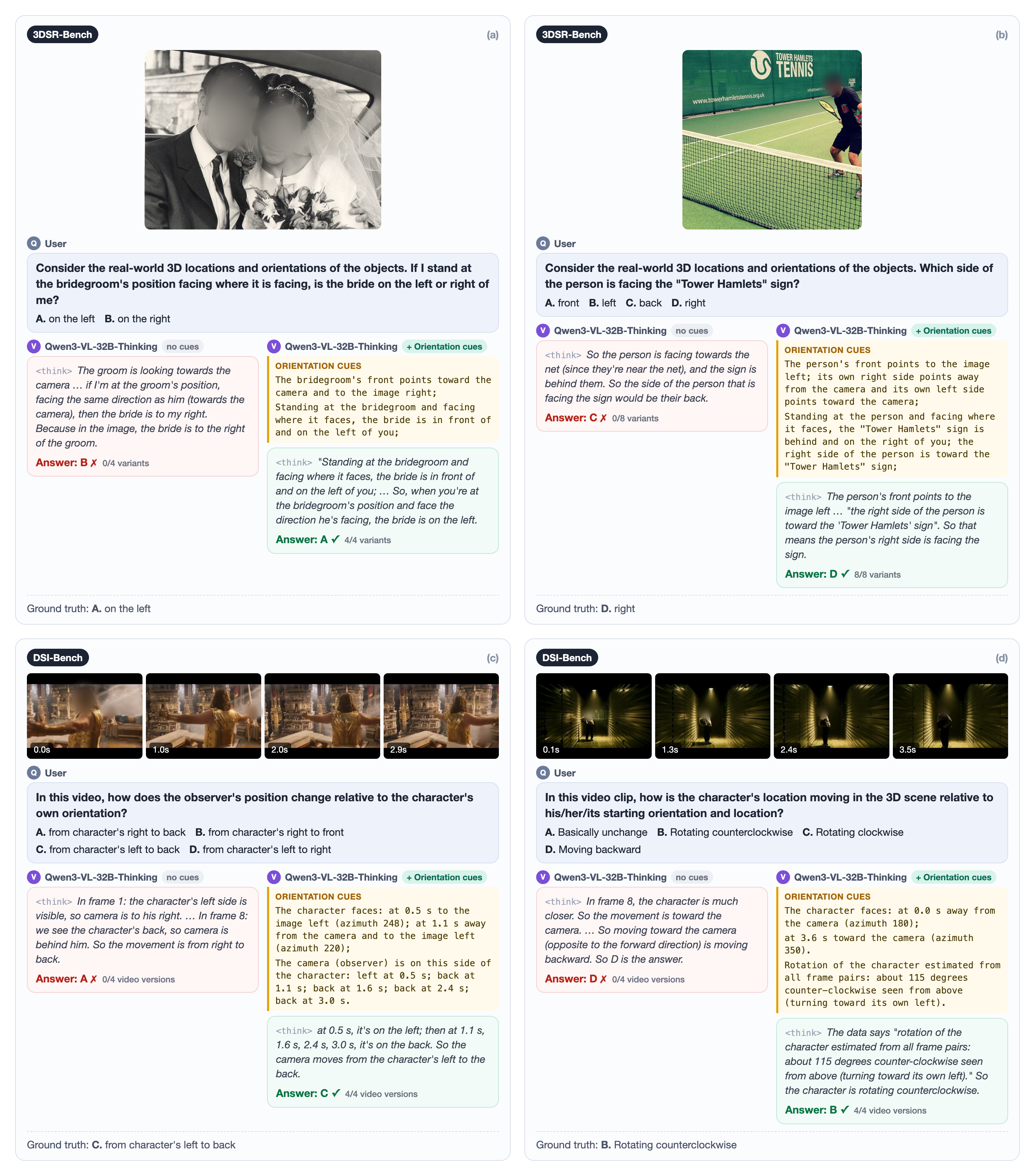}
  \caption{\textbf{Spatial reasoning examples with orientation cues.}
  Qwen3-VL-32B-Thinking responses without and with \model{} cues.
  \textit{(a,b)} 3DSR-Bench image questions concern object-relative position and facing sides. \textit{(c,d)} DSI-Bench video questions concern observer motion relative to a character's orientation and the character's rotation, with excerpts of supplied cues and correct counts across variants.}
  \label{fig:vlm_qualitative}
\end{figure*}

\smallskip
\parhead{Qualitative examples.}
Figure~\ref{fig:vlm_qualitative} shows that supplying \model{} cues corrects Qwen3-VL-32B-Thinking predictions across evaluated variants on both object-viewpoint left--right questions (3DSR-Bench) and camera- vs.\ object-motion questions (DSI-Bench).

\section{More Qualitative Examples}
\label{sec:supp_more_qualitative}

We provide an offline interactive HTML viewer at \texttt{qualitative\_examples/index.html} in the supplementary archive containing 31 video results organized into three tabs:
\begin{itemize}
    \item \textbf{Benchmark Results (17 videos):} Side-by-side comparisons across six \benchmark{} datasets: DAIR-V2X (4), A2D2 (3), Objectron (4), PFERD (1), 3DDogs-Lab (3), and 3DPW (2). Each clip stacks OriAny.V2$^*$ with per-track Kalman filtering (top), \model{} (middle), and translucent ground truth (bottom) on the same frames, visualizing all annotated objects with color-coded semantic axes (red: front, green: right, blue: up) at each dataset's evaluation frame rate.
    \item \textbf{In-the-Wild Videos (11 videos):} \model{} predictions on out-of-domain internet videos without ground truth (using Grounding DINO proposals tracked with ByteTrack), spanning diverse scenes and categories including giraffes and zebras, lions, a sea turtle, an elephant herd, cyclists, a humanoid robot, wild horses, sheep, flamingos, geese, and street pedestrians.
    \item \textbf{Failure Cases (3 videos):} Challenging scenarios using Grounding DINO and ByteTrack illustrating (i)~physically implausible scenes with conflicting context and scale cues (sharks and sea turtles swimming in a flooded city street), (ii)~very small distant objects with limited visual cues that are hard to orient properly (an aerial motorboat curving across a bay), and (iii)~dense multi-object occlusion where crowded overlapping instances make consistent orientation more difficult (a beach penguin colony exhibiting an orientation flip on one penguin).
\end{itemize}

\section{Analysis of Anchored Orientation Synchronization}
\label{sec:supp_aos}

Anchored Orientation Synchronization (AOS, Sec.~\ref{sec:orientation_sync}) selects, for each track, the per-frame
candidate orientations that best agree with the predicted relative rotations, and links
consecutive windows through a soft anchor. We analyze where this helps and the effect of two
design choices: the pairwise term of Eq.~\eqref{eq:sync_energy} and the anchor between windows. Neither analysis
requires retraining.

\paragraph{Consistency over longer spans.}
As discussed in Sec.~\ref{sec:orientation_sync}, the per-frame distributions $q^l_{w,j}$ can peak both at the correct
azimuth and $180^\circ$ away from it, so the most likely mode may switch from frame to frame,
and windows are processed independently. The last two rows of Table~\ref{tab:component_ablation} share the same network
weights and differ only in whether AOS is applied. The video metrics of Table~\ref{tab:component_ablation} are computed
over pairs of consecutive observations (Sec.~\ref{sec:metrics}); Table~\ref{tab:supp_aos_pairs} evaluates
the same two sets of predictions on pairs of observations further apart in time, applying the
consistency criterion of Sec.~\ref{sec:metrics} unchanged. By construction, the first row coincides with
Table~\ref{tab:component_ablation}. The gain grows with the temporal gap between the two observations, from $+2.4$ points
for consecutive observations to $+3.1$ and $+6.4$ points for observations six and twelve steps
apart. Over all consecutive pairs, the gain of $+2.36$ points has a 95\% confidence interval of
$[1.94, 2.83]$ (paired bootstrap, 1{,}000 resamples of tracks within each dataset, percentile
method).

\begin{table}[t]
\centering
\small
\setlength{\tabcolsep}{5pt}
\begin{tabular}{lccc}
\toprule
Observation pairs & w/o AOS & w/ AOS & $\Delta$ \\
\midrule
Consecutive (Table~\ref{tab:component_ablation}) & 55.81 & 58.17 & $+2.36$ \\
Six steps apart       & 46.86 & 49.96 & $+3.10$ \\
Twelve steps apart    & 41.29 & 47.73 & $+6.44$ \\
\bottomrule
\end{tabular}
\caption{\textbf{AOS over longer spans.} CAcc@15 (\%) averaged over the nine CORO-B datasets
for the last two rows of Table~\ref{tab:component_ablation} (same network, without and with AOS), by temporal gap;
$\Delta$ in points. For a gap of $g$, the consistency criterion of Sec.~\ref{sec:metrics} is applied to
observations $g$ steps apart along a track, where one step is the spacing of consecutive
observations in Sec.~\ref{sec:metrics}; each row averages over the tracks that contain such pairs.}
\label{tab:supp_aos_pairs}
\end{table}

\paragraph{Design choices.}
Table~\ref{tab:supp_aos_parts} varies these choices at inference time, with all network weights
fixed. Re-running the full procedure on the cached network outputs reproduces the last row of
Table~\ref{tab:component_ablation} to within 0.06 points of CAcc@15 (58.23 vs.\ 58.17) and $0.02^\circ$ of CMed
(11.80 vs.\ 11.82). Selecting the candidate with the highest raw score in each frame, without
re-scoring or synchronization, loses 2.1 points. This row differs slightly from the w/o AOS row
of Table~\ref{tab:component_ablation} (55.81), which takes the most likely bin of each angle independently rather than the
most likely candidate orientation. Removing the pairwise term ($\lambda{=}0$) together with the
anchor, keeping only the re-scored unary costs $u_j$, loses 1.5 points, and removing only the
anchor loses 0.4 points.

\begin{table}[t]
\centering
\small
\setlength{\tabcolsep}{4pt}
\resizebox{\linewidth}{!}{%
\begin{tabular}{lccc}
\toprule
Variant & CAcc@15$\uparrow$ & CMed$\downarrow$ & $\Delta$ CAcc \\
\midrule
Highest raw-score candidate (no sync.)          & 56.17 & 12.43 & $-2.06$ \\
Re-scored unary only ($\lambda{=}0$, no anchor) & 56.72 & 12.16 & $-1.51$ \\
Without anchor between windows                  & 57.85 & 11.90 & $-0.38$ \\
\midrule
Full AOS                                        & \textbf{58.23} & \textbf{11.80} & -- \\
\bottomrule
\end{tabular}
}
\caption{\textbf{Design choices of AOS.} Inference-time variants on the same network, averaged
over the nine CORO-B datasets (CAcc@15 in \%, CMed in degrees); $\Delta$ is relative to full
AOS, re-run on the cached network outputs (Table~\ref{tab:component_ablation}: 58.17, $11.82^\circ$).}
\label{tab:supp_aos_parts}
\end{table}

\begin{table*}[!t]
\centering
\caption{\textbf{Training-data inventory.}
Per-source breakdown of \trainingdata{}.
Videos count distinct sequences, frames count sampled instances, and objects count per-frame annotations. $\dagger$ marks yaw-only supervision, and dashes denote inapplicable counts.}
\label{tab:dataset}
\label{supp:tab:relative_training}
\small
\setlength{\tabcolsep}{4pt}
\renewcommand{\arraystretch}{0.92}
\resizebox{0.92\linewidth}{!}{%
\begin{tabular}{llrrr}
\toprule
\rowcolor{gray!20} \multicolumn{5}{c}{\textbf{Absolute and relative orientation supervision}} \\
Source & Scenery / content & Videos & Frames & Objects \\
\midrule
\multicolumn{5}{l}{\textit{Synthetic scenes \& multi-view renders (13)}} \\
Habitat3D & Indoor furniture and humans & 1,000 & 600,000 & 10,454,252 \\
Infinigen~\cite{raistrick2024indoors} & Procedural indoor furniture and objects & 483 & 149,411 & 959,236 \\
IndoorFurnitureWorld & Indoor furniture & 250 & 75,000 & 344,823 \\
MetaDrive~\cite{li2022metadrive} & Driving / vehicles and pedestrians & 8,933 & 388,238 & 2,182,390 \\
MetaUrban~\cite{wu2025metaurban} & Urban sidewalks / mixed agents & 1,023 & 304,229 & 2,737,462 \\
Virtual KITTI 2~\cite{cabon2020virtualkitti} & Synthetic road vehicles & 50 & 19,950 & 124,209 \\
DIMOS~\cite{zhao2023dimos} & Indoor human--object interaction & 100 & 7,300 & 39,553 \\
FallingThings~\cite{tremblay2018fallingthings} & Household / YCB objects & 270 & 51,327 & 171,842 \\
NOCS (CAMERA)~\cite{wang2019nocs} & Synthetic tabletop objects / real backgrounds & 27,498 & 243,755 & 607,611 \\
AnimalWorld~\cite{quaternius2021animals} & Outdoor quadruped animals & 500 & 50,000 & 50,000 \\
DeformingThings4D~\cite{li2021deformingthings} & Animated animals & 1,373 & 64,449 & 64,449 \\
ObjectPan & Object-centric multi-view renders & 1,241 & 111,690 & 111,690 \\
OAData~\cite{wang2025orientanythingv2} & General objects / multi-view renders & -- & 1,348,496 & 1,348,496 \\
\multicolumn{5}{l}{\textit{Real humans \& animals (9)}} \\
HuMMan~\cite{cai2022humman} & Humans / capture studio & 3,390 & 90,720 & 90,720 \\
Hi4D~\cite{yin2023hi4d} & Humans / close interaction & 800 & 95,560 & 191,120 \\
ZJU-MoCap~\cite{peng2021neuralbody} & Humans / capture studio & 203 & 195,458 & 195,458 \\
BEHAVE~\cite{bhatnagar2022behave} & Human--object interaction & 132 & 149,511 & 149,511 \\
EMDB~\cite{kaufmann2023emdb} & Humans / in-the-wild motion & 90 & 104,972 & 104,972 \\
RICH~\cite{huang2022rich} & Humans / indoor and outdoor & 62 & 31,396 & 31,396 \\
MuPoTS-3D~\cite{mehta2018mupots} & Multiple humans / indoor and outdoor & 20 & 8,370 & 20,760 \\
PedX~\cite{kim2019pedx} & Pedestrians / street intersections & 20 & 25,888 & 6,506 \\
AcinoSet~\cite{joska2021acinoset} & Cheetahs / wildlife reserve & 471 & 67,039 & 67,039 \\
\multicolumn{5}{l}{\textit{Real driving (7)}} \\
Argoverse 2 Sensor~\cite{wilson2023argoverse2}$^\dagger$ & Driving / vehicles and cyclists & 4,873 & 692,917 & 6,890,820 \\
Waymo~\cite{sun2020waymo}$^\dagger$ & Driving / vehicles, people, and cyclists & 3,900 & 629,498 & 5,246,079 \\
PandaSet~\cite{pandaset}$^\dagger$ & Road vehicles & 583 & 43,533 & 234,546 \\
Argoverse 1 Tracking~\cite{chang2019argoverse}$^\dagger$ & Driving / vehicles and cyclists & 64 & 80,955 & 628,537 \\
KITTI Tracking~\cite{geiger2013kitti}$^\dagger$ & Driving / vehicles, people, and cyclists & 21 & 7,794 & 46,455 \\
KITTI-360~\cite{liao2022kitti360}$^\dagger$ & Driving / vehicles, people, and riders & 9 & 13,182 & 26,039 \\
KITTI~\cite{geiger2012kitti}$^\dagger$ & Driving / vehicles, people, and cyclists & -- & 7,481 & 39,590 \\
\multicolumn{5}{l}{\textit{Real indoor \& general objects (2)}} \\
ImageNet3D~\cite{ma2024imagenet3d} & General objects / real images & -- & 30,233 & 32,133 \\
NAVI~\cite{jampani2023navi} & Household objects and toys & 495 & 21,950 & 21,950 \\
\midrule
\textbf{Subtotal} & \textbf{31 datasets} & \textbf{57,854} & \textbf{5,710,302} & \textbf{33,219,644} \\
\midrule
\rowcolor{gray!20} \multicolumn{5}{c}{\textbf{Additional relative-only supervision (camera-rotation pairs)}} \\
Source & Scenery / content & Videos & Frames & Pairs \\
\midrule
CO3Dv2~\cite{reizenstein2021co3d} & Common objects / handheld capture & 88 & 12,616 & 25,096 \\
DTTD-Mobile~\cite{huang2025dttd} & Tabletop objects & 100 & 27,247 & 120,000 \\
MOPED~\cite{park2020latentfusion} & Indoor household objects & 33 & 3,280 & 8,339 \\
Wild6D~\cite{fu2022wild6d} & Tabletop category objects & 176 & 44,426 & 94,203 \\
\midrule
\textbf{Subtotal} & \textbf{4 additional datasets} & \textbf{397} & \textbf{87,569} & \textbf{247,638} \\
\midrule
\textbf{Total} & \textbf{35 datasets} & \textbf{58,251} & \textbf{5,797,871} & \textbf{33,219,644} \\
\bottomrule
\end{tabular}}
\end{table*}

\begin{table*}[!t]
\centering
\caption{\textbf{Evaluation-data inventory.}
Frames count source images or sampled video frames, and objects count per-frame annotations.}
\label{tab:evaluation_dataset_stats}
\label{supp:tab:evaluation}
\label{supp:tab:relative_eval}
\small
\setlength{\tabcolsep}{4pt}
\renewcommand{\arraystretch}{0.98}
\resizebox{\linewidth}{!}{%
\begin{tabular}{llrrr}
\toprule
Benchmark & Scenery / content & Videos & Frames & Objects \\
\midrule
\rowcolor{gray!20} \multicolumn{5}{c}{\textbf{Absolute image evaluation}} \\
REAL275~\cite{wang2019nocs} & Indoor household objects & -- & 2,754 & 16,115 \\
SUN-RGBD~\cite{song2015sunrgbd} & Indoor scenes / furniture and objects & -- & 5,005 & 31,098 \\
ARKitScenes~\cite{baruch2021arkitscenes} & Indoor scenes / furniture and appliances & -- & 7,610 & 36,760 \\
ZOD Frames~\cite{zod2023} & Outdoor driving / vehicles and personal mobility & -- & 11,178 & 134,251 \\
Pascal3D+~\cite{xiang2014pascal3d} & General rigid objects & -- & 2,136 & 2,136 \\
ImageNet3D~\cite{ma2024imagenet3d} & General rigid objects & -- & 29,985 & 31,678 \\
ObjectNet3D~\cite{xiang2016objectnet3d} & General rigid objects & -- & 44,722 & 99,413 \\
Ori-COCO~\cite{wang2025orientanything,lin2014coco} & Everyday COCO objects & -- & 889 & 889 \\
Pix3D~\cite{sun2018pix3d} & Furniture and tools & -- & 1,896 & 1,896 \\
\midrule
\textbf{Total} & \textbf{9 image benchmarks} & -- & \textbf{106,175} & \textbf{354,236} \\
\midrule
\rowcolor{gray!20} \multicolumn{5}{c}{\textbf{Absolute video evaluation (\benchmark{})}} \\
3DPW~\cite{marcard2018threedpw} & Humans / in-the-wild motion & 24 & 24,547 & 35,515 \\
EgoBody~\cite{zhang2022egobody} & Humans / indoor interaction & 21 & 31,800 & 63,600 \\
PFERD~\cite{li2024pferd} & Horses / riding arena & 609 & 77,684 & 77,684 \\
3DDogs-Lab~\cite{shooter2024threeddogs} & Dogs / indoor lab & 41 & 1,046 & 1,046 \\
ONCE~\cite{mao2021once} & Driving / vehicles, people, and cyclists & 154 & 3,174 & 28,440 \\
nuScenes~\cite{caesar2020nuscenes} & Driving / vehicles and cyclists & 150 & 137,283 & 137,283 \\
DAIR-V2X-Seq~\cite{yu2023v2xseq} & Driving / road intersections & 52 & 7,060 & 78,095 \\
A2D2~\cite{geyer2020a2d2} & Driving / vehicles and cyclists & 18 & 3,411 & 9,839 \\
Objectron~\cite{ahmadyan2021objectron} & Everyday objects / handheld capture & 1,085 & 271,128 & 271,128 \\
\midrule
\textbf{Total} & \textbf{9 video benchmarks} & \textbf{2,154} & \textbf{557,133} & \textbf{702,630}\\
\midrule
\rowcolor{gray!20} \multicolumn{5}{c}{\textbf{Symmetry evaluation}} \\
Omni6DPose~\cite{zhang2024omni6dpose} & General objects / rendered views & -- & 419 & 419 \\
\midrule
\rowcolor{gray!20} \multicolumn{5}{c}{\textbf{Relative-rotation evaluation}} \\
Benchmark & Scenery / content & \multicolumn{2}{r}{Low-angle pairs} & Large-angle pairs \\
\midrule
LINEMOD~\cite{hinterstoisser2012linemod} & Household objects / cluttered tabletop & \multicolumn{2}{r}{5,796} & 2,600 \\
YCB-Video~\cite{xiang2018posecnn} & Household / YCB objects & \multicolumn{2}{r}{1,436} & 1,800 \\
OnePose~\cite{sun2022onepose} & Indoor household objects & \multicolumn{2}{r}{3,166} & 2,000 \\
OnePose++~\cite{he2022oneposepp} & Low-texture household objects & \multicolumn{2}{r}{2,751} & 1,800 \\
HomebrewedDB~\cite{kaskman2019homebreweddb} & Toys and household objects & \multicolumn{2}{r}{2,000} & 1,998 \\
PhoCaL~\cite{wang2022phocal} & Reflective / transparent household objects & \multicolumn{2}{r}{2,000} & 1,998 \\
HANDAL~\cite{guo2023handal} & Hand-held tools & \multicolumn{2}{r}{2,000} & 1,998 \\
\midrule
\textbf{Total} & \textbf{7 relative-rotation benchmarks} & \multicolumn{2}{r}{\textbf{19,149}} & \textbf{14,194} \\
\bottomrule
\end{tabular}}
\end{table*}

\FloatBarrier 

\end{document}